\documentclass{article}

\usepackage[preprint,nonatbib]{corl_2026}
\usepackage[square,numbers,sort&compress]{natbib}
\usepackage{microtype}
\usepackage{amsmath,amssymb,dsfont}
\usepackage{graphicx}
\usepackage{booktabs,multirow,makecell}
\usepackage[table]{xcolor}
\usepackage{colortbl}
\usepackage{caption}

\title{\fontsize{15.5}{19.5}\selectfont Soft Impedance Learning in Musculoskeletal Simulation\\ Enables Versatile Knee Exoskeleton Control}

\author{
  Ilseung Park$^{*,\dagger}$ \quad
  Itak Choi$^{\dagger}$ \quad
  Rajiv Joshi \quad
  Jimin An \quad
  Yuexin Luo \quad
  Inseung Kang \\
  \vspace{0.35em} \\
  Department of Mechanical Engineering, Carnegie Mellon University \\
  \texttt{ilseungp@andrew.cmu.edu}
}

\begin{document}
\maketitle
{\makeatletter\let\@footnotetext\H@@footnotetext\makeatother\renewcommand{\thefootnote}{*}\footnotetext{Corresponding author (\texttt{ilseungp@andrew.cmu.edu}). \quad $^{\dagger}$Equal contribution.}}

\begin{abstract}
Knee exoskeletons can reduce user effort, but scaling assistance across changing walking speeds and terrains currently requires extensive human testing, data collection, and controller tuning. Here, we present a musculoskeletal simulation framework that pairs an adversarially learned human motion prior with hybrid soft impedance control to develop bilateral knee assistance across level ground, ramps, and stairs without human trials during training. Guided by the motion prior to preserve versatile, human-like gait, the policy optimizes simulated physiological and mechanical objectives to generate compact impedance commands that are distilled into a wearable controller driven solely by onboard sensors. In nine healthy adults walking on $15^{\circ}$ treadmill ramps, assistance reduced positive biological knee work by 29.1\% and lowered vastus medialis activity by 13.4\% during ascent and 17.6\% during descent, compared with walking without the exoskeleton. Outdoors, the deployed controller scaled extension torque with self-selected walking speed across terrains while preserving the assistance profiles learned in simulation. These findings establish a scalable pathway from computational design to adaptive knee exoskeleton control that delivers measurable human benefits and operates beyond controlled laboratory settings.
\end{abstract}

\setcounter{topnumber}{1}
\setcounter{totalnumber}{1}
\section{Introduction}

Powered lower-limb exoskeletons can reduce physical effort during locomotion \cite{zhang2026versatile,siviy2023opportunities,kim2019reducing} and improve mobility in people with gait impairments \cite{kim2024soft,kang2025online,pruyn2026portable,zhang2026towards,lerner2017lower}. Moving these laboratory gains into everyday use requires assistance that scales across users, walking speeds, and terrains without prohibitive experimental overhead \cite{siviy2023opportunities,slade2022personalizing}. This scaling challenge is particularly acute at the knee, where changing terrain reverses the joint's mechanical function: ascending ramps and stairs demands high positive power to lift the body, whereas descending requires controlled energy absorption alongside stance-phase body support \cite{nuckols2020mechanics}. Although powered knee exoskeletons can supplement biological knee moments and reduce quadriceps demand or fatigue \cite{lee2024ai,divekar2024versatile,gunnell2025powered,meagher2025biomechanical,lee2020effects,maclean2019energetics,shepherd2017design}, extending assistance to every new speed or terrain currently requires repeated human experiments, data collection, and controller tuning.

Leading experimental control paradigms address adaptability directly but remain constrained by this human-data bottleneck. Human-in-the-loop optimization refines assistance from measured physiological responses such as metabolic cost or muscle activity, yielding clear energetic \cite{poggensee2021adaptation,zhang2017human,ding2018human,franks2021comparing} and muscular benefits \cite{han2021selection} and enabling real-world personalization through wearable sensing \cite{slade2022personalizing}. Still, wearers must walk under each candidate setting long enough for physiological responses to stabilize, making experimental search across many tasks and users costly \cite{slade2024human}. Biological joint-moment estimation offers a continuous, task-agnostic alternative that predicts joint torque demands directly from wearable sensors without explicit gait-phase or terrain classification \cite{molinaro2024task,molinaro2024estimating}. In practice, training end-to-end moment estimators demands synchronized motion capture, force measurements, and paired wearable signals across the full target range of users and activities \cite{scherpereel2023human,molinaro2024estimating,molinaro2024task,scherpereel2025deep}. In addition, accurate moment prediction provides a reference for torque scaling but does not by itself establish how the resulting assistance alters wearer effort.

\begin{figure}[t!]
  \centering
  \includegraphics[width=\linewidth]{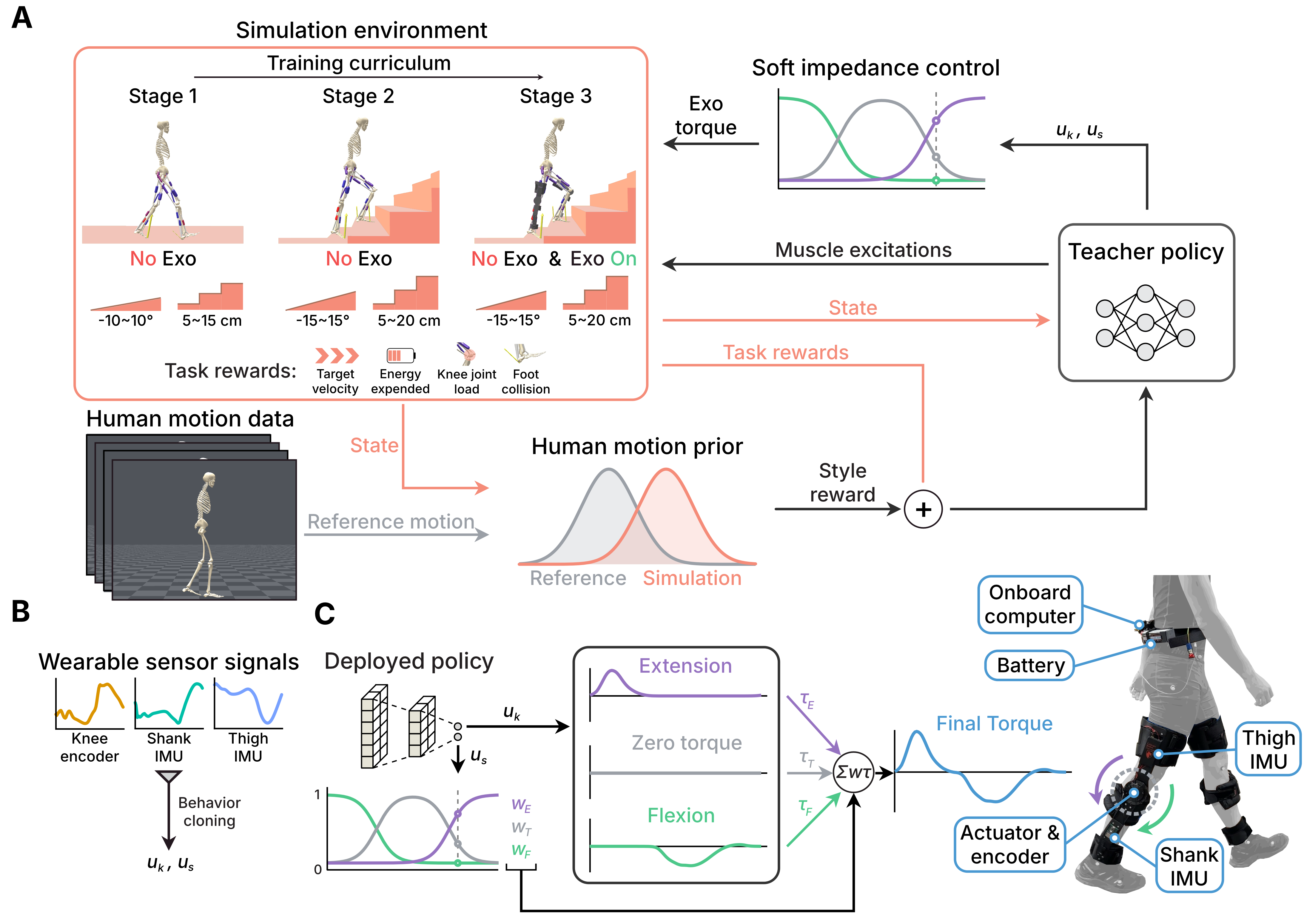}
  \caption{\textbf{Learning knee assistance in simulation and transferring it to a wearable controller.} (\textbf{A}) In musculoskeletal simulation, a teacher policy learned muscle excitations and bilateral knee stiffness and blending commands using task, physiological, and mechanical objectives combined with an adversarially learned human motion prior across a three-stage curriculum (\emph{No Exo} and \emph{Exo On}). (\textbf{B}) Behavior cloning used short windows of simulated knee encoder and inertial measurement unit (IMU) signals to learn the teacher's stiffness ($u_k$) and blending ($u_s$) commands. (\textbf{C}) The deployed temporal convolutional network (TCN) generated these commands from live wearable signals. Soft impedance control weighted and summed the extension, zero-torque transition, and flexion contributions to generate exoskeleton torque.}
  \label{fig:overall_framework}
\end{figure}

Unlike joint-moment labels or physiological response trials, human kinematics are widely accessible from public motion datasets and video-based reconstruction \cite{mahmood2019amass,shin2024wham}. While kinematic recordings describe how the body moves, they do not specify exoskeleton torque or how assistance changes muscular demand. Physics-based musculoskeletal simulation bridges this gap by modeling muscle-tendon force generation and dynamic interactions among the body, ground, and exoskeleton, allowing reinforcement learning to evaluate candidate assistance against task, physiological, and mechanical objectives before human testing \cite{choi2026musculoskeletal,yuan2026staged}. Recent studies have successfully transferred simulation-trained controllers to physical devices, primarily hip exoskeletons, over a limited set of tasks or walking speeds \cite{park2026learning,barati2026end,yuan2026staged}. However, it remains unclear whether simulation-trained controllers can deliver wearable knee assistance across diverse terrains and speeds while producing measurable biomechanical benefits during human walking.

Extending simulation-based assistance learning across terrains requires simulated gait to remain biomechanically realistic as slopes, steps, speeds, and exoskeleton torques vary. Existing simulation approaches generally navigate this requirement from two directions. Bottom-up methods use reflex-based controllers or reinforcement learning with biomechanically informed reward functions to generate walking without motion demonstrations \cite{barati2026end,park2026learning,geyer2010muscle,schumacher2025emergence}. These methods are versatile in principle, but reward shaping becomes increasingly difficult across broader task spaces, and simulated gait can diverge from realistic human movement under challenging conditions \cite{heess2017emergence, song2021deep}. In contrast, top-down motion imitation tracks recorded reference trajectories to produce closely matched human-like kinematics \cite{peng2018deepmimic,yuan2026staged,choi2026musculoskeletal}, but remains rigid and constrained to the conditions represented in the reference dataset, often requiring trajectory selection or adaptation as terrain geometry changes. Learning a human motion prior adversarially from collections of recorded movement bridges these two strategies \cite{peng2021amp}. The motion prior acts as a relaxed form of motion imitation that evaluates the distribution of motion transitions rather than per-instant pose targets. It preserves biomechanically plausible gait while retaining the versatility needed to adapt movement and assistance across varying speeds and terrains.

Here, we combined an adversarially learned human motion prior with musculoskeletal simulation and soft impedance control to develop wearable bilateral knee assistance across level ground (LG), ramp ascent (RA) and descent (RD), and stair ascent (SA) and descent (SD) (Fig.~\ref{fig:overall_framework}). Rather than predicting raw exoskeleton torque directly, the simulation-trained teacher policy output knee stiffness and continuous blending commands that combined flexion, zero-torque transition, and extension behaviors with the current knee state. This hybrid representation anchors learned control to the physical impedance relationships used in rule- and model-based exoskeletons \cite{medrano2023real,lee2024ai,divekar2024versatile}. Training was guided by the motion prior alongside speed and physiological objectives through a three-stage curriculum and required neither experimentally measured joint-moment labels nor prescribed torque targets. We then distilled the teacher policy into a neural network that reproduced these commands in real time from short windows of wearable-sensor signals \cite{lee2020learning}.

We evaluated this framework from computational learning through real-world hardware deployment and human biomechanics. We first assessed whether the motion-prior-guided model produced biomechanically plausible gait and whether learned assistance reduced simulated knee loading across all five locomotor conditions. Next, we tested whether the distilled controller scaled assistance across self-selected outdoor speeds and terrains while preserving simulation-trained torque waveforms. Finally, we quantified whether assistance reduced biological knee work and muscle activity during treadmill ramp walking compared with walking without the exoskeleton. This work establishes a scalable pathway from simulation-based learning to wearable, terrain- and speed-dependent knee assistance with measurable human benefits.

\section{Results}

\subsection{Biomechanical agreement between simulated and human gait}
\begin{figure}[b!]
  \centering
  \includegraphics[width=\linewidth]{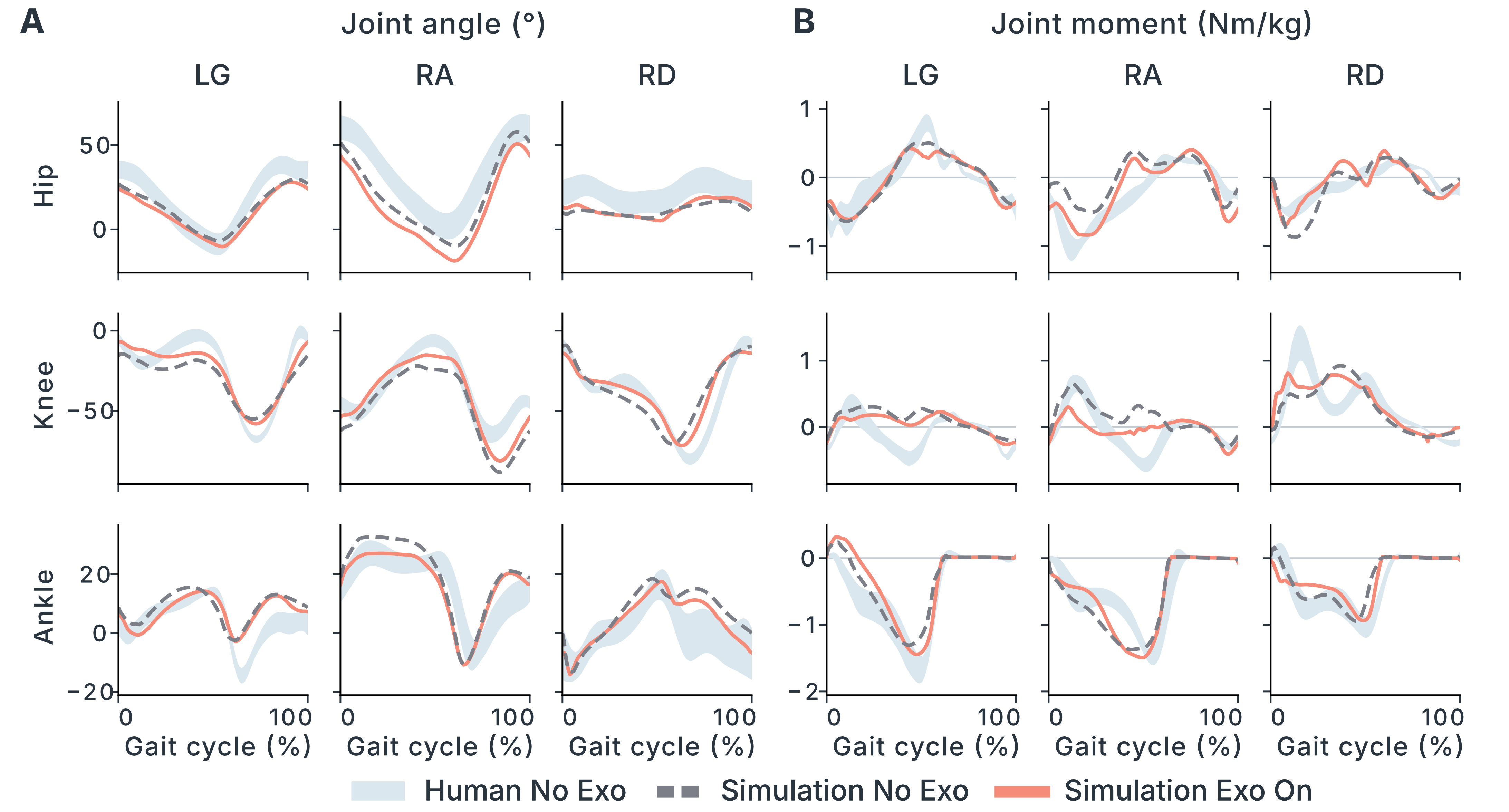}
  \caption{\textbf{Simulated and human lower-limb biomechanics during level and ramp walking.} (\textbf{A}) Sagittal-plane joint angles and (\textbf{B}) body-mass-normalized joint moments for the hip, knee, and ankle (rows) during level ground (LG, 1.2~m/s), $15^{\circ}$ ramp ascent (RA, 0.8~m/s), and $15^{\circ}$ ramp descent (RD, 0.8~m/s). Pale blue bands show human mean~$\pm$~standard deviation without an exoskeleton (nine participants for ramps; public dataset for LG). Dashed gray lines and solid coral lines show mean simulated profiles for \emph{No Exo} and \emph{Exo On}, respectively, averaged across three training seeds.}
  \label{fig:human_likeness}
\end{figure}

We first evaluated whether the motion-prior-guided planar musculoskeletal model, trained across all five locomotor conditions, produced biomechanically plausible gait without the exoskeleton relative to human reference profiles. Comparisons covered three conditions: LG at 1.2~m/s and RA and RD on $15^{\circ}$ slopes at 0.8~m/s (Fig.~\ref{fig:human_likeness}).

The model reproduced swing-phase knee flexion across all three conditions (Fig.~\ref{fig:human_likeness}A). Knee angles showed the strongest agreement among the three joints, with a mean coefficient of determination ($R^2$) of $0.56 \pm 0.15$ across conditions (mean~$\pm$~standard deviation), whereas hip and ankle angles agreed less closely during RD. Overall joint-angle root-mean-square error (RMSE) across all joints and tested conditions was $10.6 \pm 3.0^{\circ}$. For joint moments, hip and ankle waveforms yielded positive $R^2$ values in all three conditions, but knee-moment $R^2$ was negative during LG and RA, with an overall RMSE of $0.27 \pm 0.08$~Nm/kg (Fig.~\ref{fig:human_likeness}B). These comparisons show that the simulated human captured primary sagittal-plane kinematics during level and ramp walking despite remaining joint-moment discrepancies, particularly at the knee.

\subsection{Terrain-dependent changes in simulated knee loading}
\begin{figure}[t!]
  \centering
  \includegraphics[width=\linewidth]{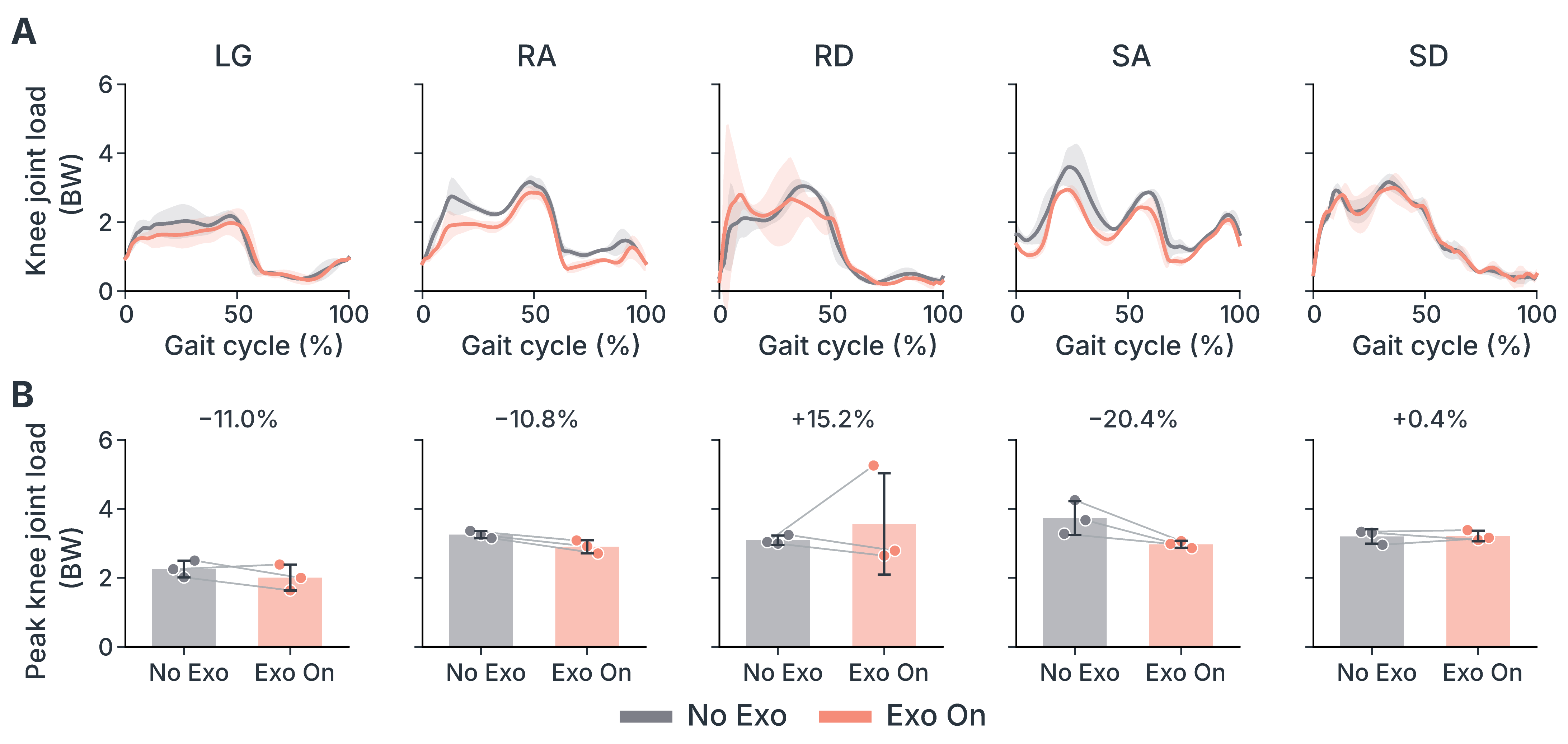}
  \caption{\textbf{Simulated knee joint loading depended on terrain.} (\textbf{A}) Right-knee load profiles across level ground (LG), ramp ascent (RA), ramp descent (RD), stair ascent (SA), and stair descent (SD) for \emph{No Exo} (gray) and \emph{Exo On} (coral); lines and shaded bands show mean~$\pm$~standard deviation across three training seeds. (\textbf{B}) Seed-specific peak knee loads (bars and error bars: mean~$\pm$~standard deviation; dots and connecting lines: individual seeds). Percentages show changes in across-seed mean peaks relative to \emph{No Exo} (BW, body weight; descriptive comparison without inferential testing).}
  \label{fig:sim_knee_joint_load}
\end{figure}

We next examined whether learned bilateral knee assistance reduced simulated knee joint loading across all five locomotor conditions despite the added device mass (Fig.~\ref{fig:sim_knee_joint_load}). From the same unassisted checkpoint, matched \emph{Exo On} (device mass and learned assistance) and \emph{No Exo} (no device or torque) policies were trained across three independent training seeds and evaluated at matched speeds across all five conditions (1.2~m/s on LG, 0.8~m/s on $15^{\circ}$ ramps, and 0.5 to 0.6~m/s on stairs).

Relative to \emph{No Exo}, \emph{Exo On} reduced mean peak knee loading across the three training seeds by 11.0\% during LG, 10.8\% during RA, and 20.4\% during SA (Fig.~\ref{fig:sim_knee_joint_load}B). In contrast, mean peak loading increased by 15.2\% during RD with large variability across training seeds, and increased by only 0.4\% during SD. Learned assistance reduced simulated peak knee loading during level and ascending locomotion.

\subsection{Transfer of learned assistance to outdoor walking}
\begin{figure}[t!]
  \centering
  \includegraphics[width=0.94\linewidth]{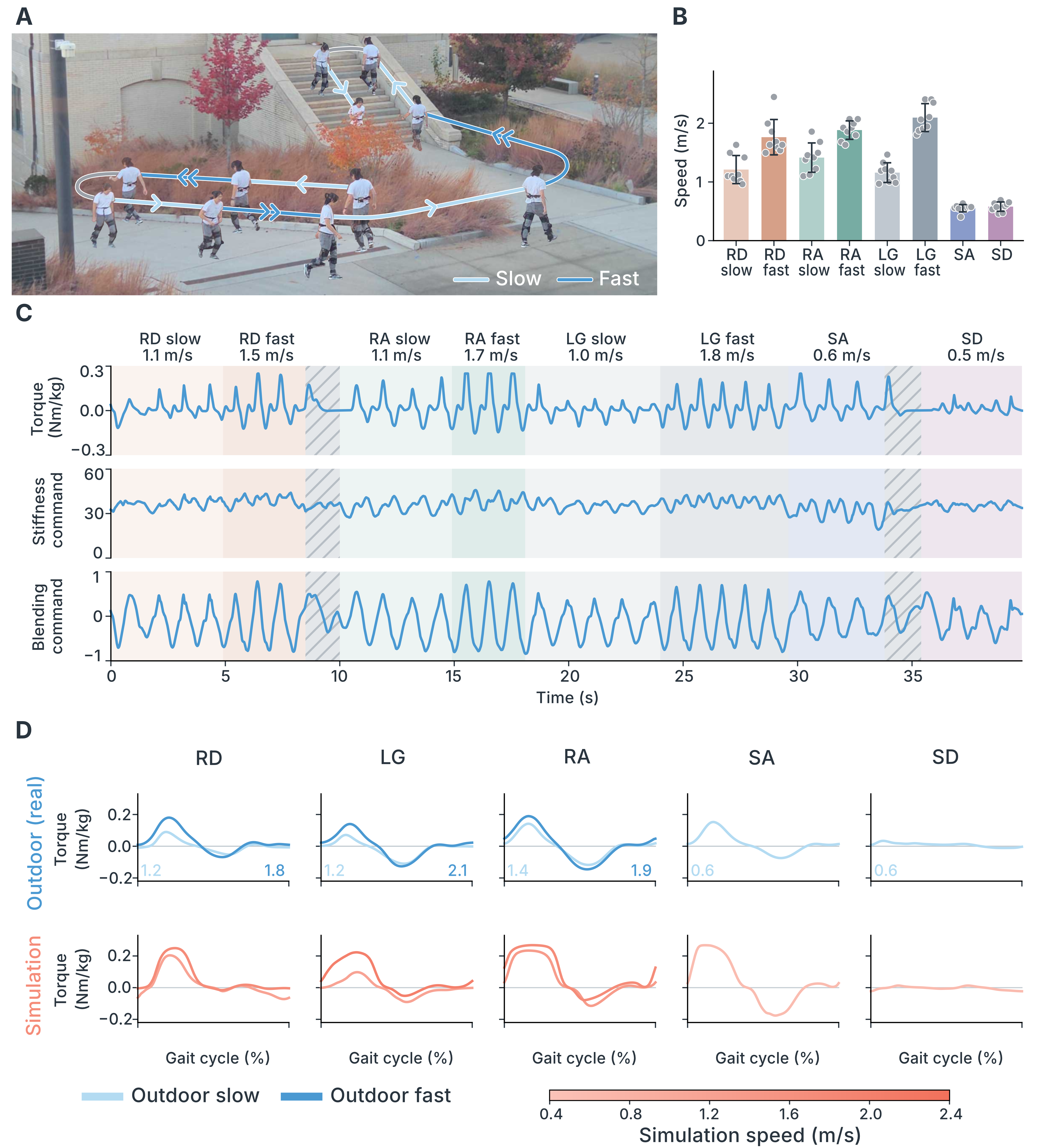}
  \caption{\textbf{Outdoor assistance varied with speed and terrain.} (\textbf{A}) Outdoor course with $10^{\circ}$ ramps (RA and RD), level ground (LG), and stairs (SA and SD; 0.15~m rise and 0.30~m tread). (\textbf{B}) Self-selected path speeds. Bars show mean~$\pm$~standard deviation, and dots show individual participants ($n=9$). (\textbf{C}) Right-knee torque, stiffness, and blending commands for one participant (AB1) across bouts (shading) and turns (hatching). (\textbf{D}) Group-mean ($n=9$) body-mass-normalized commanded outdoor torque (blue) and seed-3 simulation torque at the closest matched speed (coral). Numbers give path speeds (m/s).}
  \label{fig:outdoor_assistance}
\end{figure}

To test physical deployment without privileged simulation states, we distilled the teacher policy into a wearable-sensor controller running in real time on a bilateral knee exoskeleton. Nine participants walked an outdoor course spanning $10^{\circ}$ RD and RA, LG, and stairs (Fig.~\ref{fig:outdoor_assistance}A), selecting their own speeds on LG, RA, and RD in response to verbal slow and fast cues. Mean speeds increased from 1.2 to 1.8~m/s during RD, from 1.4 to 1.9~m/s during RA, and from 1.2 to 2.1~m/s on LG, while stair speeds averaged 0.6~m/s for both SA and SD (Fig.~\ref{fig:outdoor_assistance}B).

Representative outdoor recordings show how commanded knee torque, stiffness, and blending commands shifted continuously across terrains and walking speeds (Fig.~\ref{fig:outdoor_assistance}C). Relative to slow walking, fast walking increased peak commanded knee extension torque by 91.3\% on RD, 93.6\% on LG ($p<0.001$ for both), and 26.7\% on RA ($p=0.003$; Fig.~\ref{fig:outdoor_assistance}D; unadjusted two-sided paired $t$-tests, $n=9$ per terrain). Teacher simulations exhibited the same upward trend in peak extension torque with walking speed.

We also assessed waveform correspondence by pairing each outdoor participant-bout profile with a speed- and terrain-matched simulation profile from the teacher policy. Matched simulation references were available for 64 of 72 participant-bouts, while the remaining eight bouts were faster than the fastest successful simulation on that terrain. Across eligible bouts, the median participant-level Pearson correlation was 0.86 (interquartile range, 0.81 to 0.88). Correspondence was lower during descent, most notably during SD with a median correlation of 0.51 across eligible participant-bouts (Fig.~\ref{fig:supp_outdoor_individual_profiles} and Appendix~\ref{sec:supp_outdoor_corr}). These outdoor results show that the deployed controller modulated assistance across self-selected speeds and terrains while preserving the torque profiles learned in simulation.

\subsection{Biomechanical effects of assistance during ramp walking}
\begin{figure}[t!]
  \centering
  \includegraphics[width=0.95\linewidth]{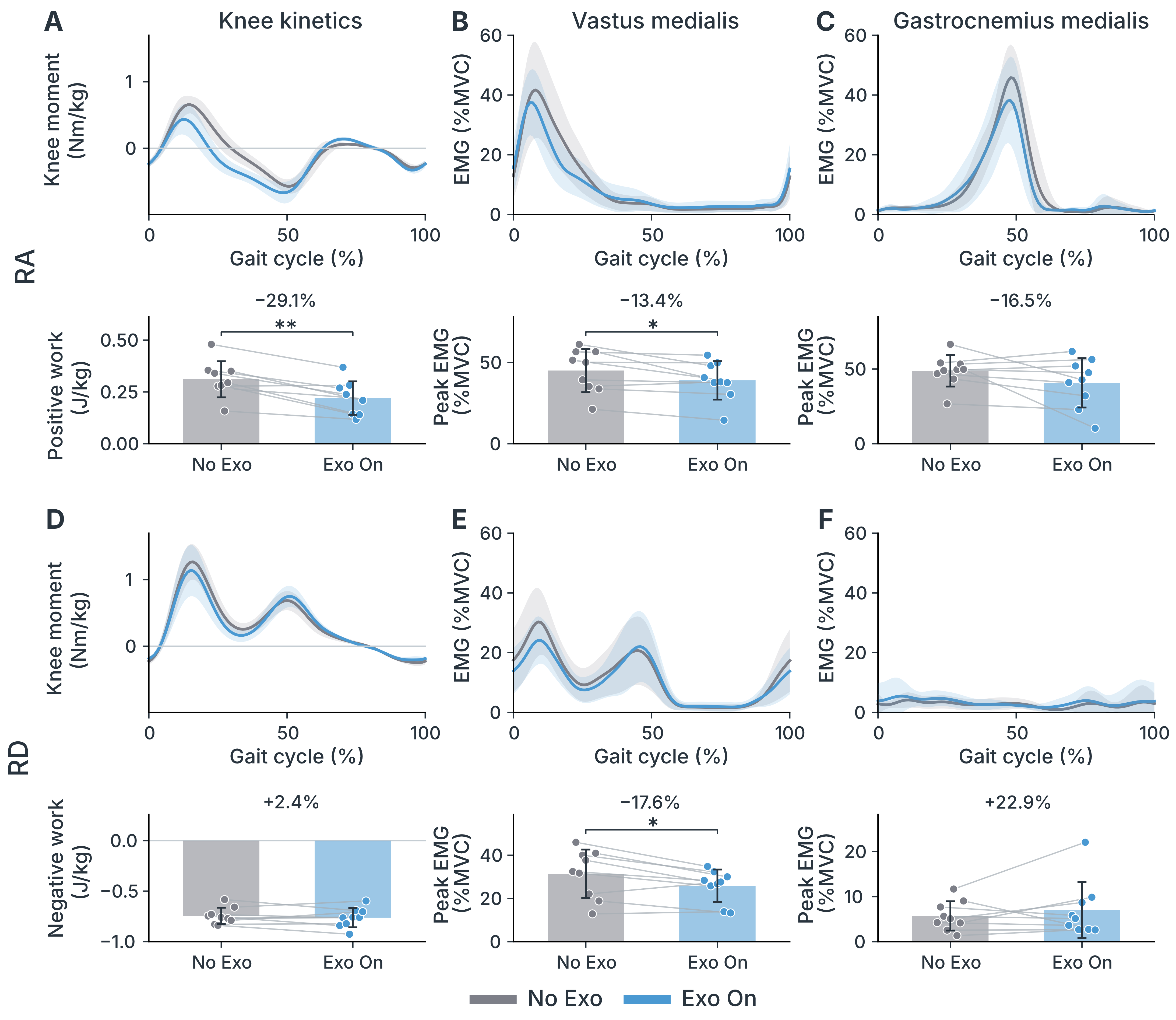}
  \caption{\textbf{Assistance reduced positive biological knee work and vastus medialis activity during ramp walking.} Knee kinetics and muscle activity during $15^{\circ}$ ramp ascent (RA; \textbf{A} to \textbf{C}) and descent (RD; \textbf{D} to \textbf{F}) for \emph{No Exo} (gray) and \emph{Exo On} (blue). (\textbf{A} and \textbf{D}) Biological knee moment and positive (\textbf{A}) or negative (\textbf{D}) knee work. (\textbf{B} and \textbf{E}) Vastus medialis (VM) and (\textbf{C} and \textbf{F}) gastrocnemius medialis (GM) EMG profiles (\%MVC, percentage of maximum voluntary contraction) and peak activity over the full gait cycle (RA) or early stance (0--25\%; RD). Lines, shading, and bars show mean~$\pm$~standard deviation; dots and gray lines show individual participants ($n=9$). Percentages show changes relative to \emph{No Exo} (work magnitude for RD). $^{*}p_{\mathrm{adj}}<0.05$ and $^{**}p_{\mathrm{adj}}<0.01$, paired $t$-test with Holm correction.}
  \label{fig:exo_effect_real}
\end{figure}

Finally, we evaluated the biomechanical effects of deployed assistance on biological knee work and muscle activity in nine healthy adults walking at 0.8~m/s during $15^{\circ}$ treadmill RA and RD (Fig.~\ref{fig:exo_effect_real}). Participants walked with active assistance in \emph{Exo On} and without the device in \emph{No Exo}, while surface electromyography (EMG) recorded vastus medialis (VM) and gastrocnemius medialis (GM) activity. Condition comparisons used two-sided paired $t$-tests with Holm correction across RA and RD separately for knee work and peak VM activity; GM activity was reported descriptively.

During RA, assistance reduced positive biological knee work by 29.1\% relative to \emph{No Exo} ($p_{\mathrm{adj}}=0.002$; Fig.~\ref{fig:exo_effect_real}A) and lowered full-cycle peak VM activity by 13.4\% ($p_{\mathrm{adj}}=0.040$; Fig.~\ref{fig:exo_effect_real}B). During RD, assistance lowered early-stance peak VM activity by 17.6\% ($p_{\mathrm{adj}}=0.040$; Fig.~\ref{fig:exo_effect_real}E), whereas the magnitude of negative biological knee work did not differ significantly (+2.4\%; $p_{\mathrm{adj}}=0.463$; Fig.~\ref{fig:exo_effect_real}D). Descriptively, peak GM activity was 16.5\% lower during RA (Fig.~\ref{fig:exo_effect_real}C) and 22.9\% higher during early stance in RD (Fig.~\ref{fig:exo_effect_real}F). Across both ramp conditions, deployed assistance reduced VM activity, and during ascent it also cut positive biological knee work by nearly 30\%.

To connect these treadmill outcomes to the simulation-trained policy, we also compared deployed and simulated assistance profiles and effects. Commanded torque and blending profiles from the deployed controller correlated closely with their simulation counterparts ($r=0.83$ to $0.95$; Fig.~\ref{fig:supp_sim_vs_real_profile}), while stiffness profiles showed closer agreement during RA ($r=0.92$) than during RD ($r=0.30$). Across outcomes, simulated and measured changes in knee work and muscle activity differed in magnitude and, for some metrics, direction (Fig.~\ref{fig:supp_simulation_human_effects}).

\section{Discussion}
Developing wearable knee assistance that adapts across speeds and terrains without extensive human data collection remains a central bottleneck in exoskeleton control. Here, we show that combining an adversarially learned human motion prior with musculoskeletal simulation and soft impedance control produces a wearable knee controller that transfers directly from simulation to physical hardware. Without joint-moment labels or prescribed torque targets, the deployed controller scaled assistance across self-selected outdoor speeds and terrains while preserving simulation-trained torque waveforms, and reduced biological knee work and VM activity during inclined treadmill walking. These findings show that assistance discovered entirely in simulation can be carried through wearable sensing to measurable benefit in people.

Extending exoskeleton control across diverse locomotor conditions hinges on capturing the diversity and versatility of human locomotion. Biological-torque controllers \cite{molinaro2024task,molinaro2024estimating} and human-in-the-loop optimization \cite{zhang2017human,slade2024human} have achieved impressive versatility and personalization, but both scale by expanding physical human data collection or experimental search for each added task \cite{scherpereel2023human,slade2024human}. Early simulation-trained hip controllers began shifting this search off the wearer \cite{park2026learning,barati2026end,yuan2026staged}. Using a human motion prior to guide musculoskeletal simulation turns multi-task generalization into a computational exploration problem: the motion prior preserves biomechanical plausibility across level ground, ramps, and stairs while simulated physiological objectives discover assistance across the task space before hardware deployment.

Equally critical to physical transfer is the hybrid control architecture provided by soft impedance control. Mapping policy outputs onto a compact, lower-dimensional parameter space (knee stiffness and continuous behavior blending) rather than raw torque lets the underlying impedance law couple assistance directly to instantaneous knee kinematics and damping \cite{medrano2023real,lee2024ai,divekar2024versatile,wen2020online}. Structuring torque generation through these model-based relationships is designed to attenuate high-frequency policy noise and promote smooth torque scaling across changing speeds and terrains, consistent with the continuous shifts in commanded torque, stiffness, and blending observed outdoors (Fig.~\ref{fig:outdoor_assistance}C). This structure also allows learned behavior to be inspected through stiffness and blending trajectories rather than torque alone (Fig.~\ref{fig:outdoor_assistance}C and Fig.~\ref{fig:supp_sim_vs_real_profile}). Because this command interface stays low-dimensional, policy distillation transfers it to onboard wearable sensing without reconstructing full-body states.

The human experiments also clarify a practical distinction between a model's value for controller discovery and its exact biomechanical fidelity. Although the planar musculoskeletal model reproduced primary gait kinematics across terrains, discrepancies remained in sagittal joint moments, particularly at the knee, stiffness transfer was weaker during RD ($r = 0.30$; Fig.~\ref{fig:supp_sim_vs_real_profile}), and simulated changes in muscle activation diverged from measured responses in magnitude and, for some outcomes, direction (Fig.~\ref{fig:supp_simulation_human_effects}). Because simulated knee loading, biological knee work, and surface EMG reflect different layers of musculoskeletal demand, agreement in one variable does not guarantee agreement in another. Even so, the controller learned in this simplified environment reduced biological knee work and VM activity during ascent and lowered early-stance VM activity during descent. Exact biomechanical reproduction was not a prerequisite for discovering beneficial knee assistance, though the resulting gains depended on both the locomotor task and the outcome metric.

Evaluating the controller outdoors addressed a complementary requirement for real-world deployment: operating smoothly outside steady-state treadmill walking. Everyday ambulation consists largely of short bouts, turns, starts and stops, and voluntary pace changes that differ from constant-speed laboratory protocols \cite{slade2022personalizing,carlisle2023optimization}. Under self-selected slow and fast walking outdoors, commanded torque scaled with speed and adapted across terrains while maintaining high waveform agreement with simulation, aside from weaker correspondence during descent, especially SD. Because biological knee work, muscle activity, and metabolic cost were not recorded outdoors, these trials show control transfer rather than outdoor energetic benefit. Quantifying physiological gains in unconstrained bouts remains an open methodological challenge, as changing speeds, terrain transitions, and transient oxygen-uptake dynamics complicate direct comparisons \cite{luciano2024move,selinger2014estimating}.

Several methodological and scope boundaries should be noted when interpreting these results. Overall development cost was not benchmarked directly against biological-torque or human-in-the-loop pipelines, and our protocol did not include ablations isolating the motion prior or comparing soft impedance control directly against end-to-end torque prediction. Because \emph{Exo On} was evaluated against walking without the device, treadmill outcomes combine device mass and active assistance. Human testing deployed a single policy distilled from one of three training seeds, and outdoor speed comparisons were unadjusted for multiple comparisons. In addition, biological moments and outdoor correlations relied on commanded rather than directly measured torque. Finally, training a sagittal-plane model on cyclic locomotion and testing healthy young adults does not establish individual-level response prediction, performance on noncyclic tasks such as turning or sit-to-stand transitions, or efficacy in clinical populations whose gait diverges from healthy training distributions \cite{kang2025online}.

Looking forward, broader motion libraries, three-dimensional musculoskeletal models, and additional sensing for load-varying tasks could extend this framework to frontal-plane stability and noncyclic transitions, with clinical studies evaluating generalization to impaired gait. Even within its current scope, this study addresses a central barrier separating wearable robotics from everyday deployment: scaling versatile assistance across speeds and terrains without extensive per-task human data collection. Pairing motion-prior exploration with hybrid soft impedance control offers a practical, deployable pathway to push wearable knee exoskeletons beyond the laboratory and into real-world human mobility.

\section{Materials and Methods}\label{sec:methods}
\subsection{Framework overview}
We developed bilateral knee assistance by training a teacher policy in musculoskeletal simulation, distilling it into a wearable-sensor network, and deploying it on a physical knee exoskeleton (Fig.~\ref{fig:overall_framework}). In simulation, a planar musculoskeletal model first learned to walk across all five locomotor conditions before bilateral knee assistance was introduced (Fig.~\ref{fig:overall_framework}A). Reinforcement learning combined target-speed tracking and human-like gait rewards with muscle metabolic, knee-loading, and torque-effort costs. The teacher policy output knee stiffness and blending commands that a soft impedance controller converted into exoskeleton torque. Using behavior cloning, we distilled this policy into a temporal convolutional network (TCN) driven by short windows of simulated wearable-sensor signals (Fig.~\ref{fig:overall_framework}B). On the physical device, the TCN operated in real time on an onboard embedded computer using live sensor inputs to command motor torque (Fig.~\ref{fig:overall_framework}C). We evaluated the deployed controller during outdoor locomotion and indoor treadmill ramp walking.

\subsection{Simulation environment and policy learning}
\subsubsection{Musculoskeletal model and virtual knee exoskeleton}
A two-dimensional sagittal-plane musculoskeletal model (74.5~kg without the exoskeleton) was implemented in SCONE \cite{geijtenbeek2019scone} using the Hyfydy physics engine \cite{geijtenbeek2021hyfydy}. The model comprised 10 degrees of freedom, 18 musculotendon actuators, one lumbar actuator, and two knee actuators representing the bilateral exoskeleton. In \emph{Exo On}, both exoskeleton mass and knee exoskeleton torques were included, whereas in \emph{No Exo} neither was present. Both conditions were initialized from the same unassisted policy checkpoint, so comparisons between \emph{Exo On} and \emph{No Exo} reflect the combined effects of device mass and exoskeleton torque.

\subsubsection{Teacher observations and actions}
The simulation-trained teacher policy controlled both the simulated muscles and the virtual knee exoskeleton. It received a 224-dimensional observation vector containing privileged simulation states not all accessible from wearable sensors. For each of the 18 muscles, observations included fiber length, fiber velocity, force, excitation, and activation. Additional observations comprised joint positions and velocities, bilateral foot positions relative to the pelvis, ground-reaction forces, knee joint loads, exoskeleton knee torques and impedance-controller states, lumbar torque and target angle, center-of-mass velocity, target walking velocity, and a forward-looking terrain height map. Global pelvis translation components were set to zero to remove dependence on absolute position. Observations were normalized using training-derived statistics and clipped before entering the policy network.

The teacher produced a 23-dimensional action vector. Eighteen actions specified muscle excitation commands between 0 and 1, one specified the target lumbar angle for a proportional--derivative controller, and the remaining four specified knee stiffness and a continuous blending command for each leg. These bilateral knee commands were converted into exoskeleton torques by the soft impedance controller described below. In \emph{No Exo}, the knee-control outputs remained part of the action vector while the resulting exoskeleton torques were held at zero.

\subsubsection{Reward design and motion prior}

To maintain human-like kinematics while learning exoskeleton assistance, we used an adversarially learned human motion prior \cite{peng2021amp}. Reference motions consisted of an in-house overground walking recording together with ramp and stair recordings from a public lower-limb biomechanics dataset \cite{scherpereel2023human}. The motion prior operated on kinematic features comprising pelvis orientation and velocity, bilateral hip, knee, and ankle angles and velocities, lumbar angle and velocity, and foot positions relative to the pelvis.

A neural-network discriminator was trained to distinguish human reference transitions from simulated transitions, with each transition defined by two consecutive kinematic states to capture inter-posture dynamics. Its output was converted into a reward encouraging motion transitions that matched the human reference distribution. Because reference transitions were sampled without assigning a target human pose to each time step, the policy could adapt movement timing across speeds and terrains. The discriminator was trained during the initial unassisted stage and then frozen, while its reward continued to guide subsequent policy learning.

The total policy reward combined this kinematic motion-prior reward with task, physiological, and mechanical objectives computed in simulation:
\begin{equation}
r=\lambda_{\mathrm{prior}}r_{\mathrm{prior}}
 +\lambda_{\mathrm{task}}r_{\mathrm{task}}.
\label{eq:policy_reward}
\end{equation}
The task-related reward combined velocity tracking with four cost terms:
\begin{equation}
\begin{aligned}
r_{\mathrm{task}}={}&w_v r_v
 -w_{\mathrm{met}}c_{\mathrm{met}}
 -w_{\mathrm{exo}}c_{\mathrm{exo}}\\
&-w_{\mathrm{load}}c_{\mathrm{load}}
 -w_{\mathrm{col}}c_{\mathrm{col}}.
\end{aligned}
\label{eq:task_reward}
\end{equation}
Here, $r_v$ rewarded target-speed tracking while discouraging excessive trunk rotation, and the four cost terms penalized muscle metabolic rate ($c_{\mathrm{met}}$), exoskeleton torque magnitude ($c_{\mathrm{exo}}$), excessive stance-phase knee loading ($c_{\mathrm{load}}$), and nonphysical contacts ($c_{\mathrm{col}}$). All coefficients were nonnegative, so the four cost terms reduced the task reward. Detailed definitions of the reward terms and discriminator architecture are provided in Appendix~\ref{sec:supp_reward}. The notation is summarized in Table~\ref{tab:supp_notation}, the curriculum-dependent coefficients are listed in Table~\ref{tab:supp_curriculum_reward_coefficients}, and the reference-motion sampling weights are listed in Table~\ref{tab:supp_amp_motion_clips}.

\subsubsection{Training curriculum and terrain randomization}

Training followed a three-stage curriculum that expanded terrain difficulty before introducing exoskeleton assistance. Stage~1 trained unassisted locomotion on LG, ramps between $-10^{\circ}$ and $10^{\circ}$, and stairs with step heights from $\pm 0.05$ to $\pm 0.15$~m. Stage~2 continued unassisted training while extending ramp slopes to $\pm 15^{\circ}$ and maximum stair heights to $\pm 0.2$~m. In Stage~3, the Stage~2 policy initialized two branches trained on the same expanded terrain distribution: \emph{Exo On}, with modeled device mass and learned bilateral assistance, and \emph{No Exo}, without device mass or exoskeleton torque.

Terrain geometry and target speed were randomized at the start of each episode. Stair tread lengths were sampled uniformly from 0.25, 0.30, 0.35, and 0.40~m, independently of step height. Target horizontal speeds were sampled uniformly from a terrain-dependent range and held constant throughout each episode. For LG and ramps, the lower bound was 0.5~m/s, whereas the upper bound decreased linearly from 2.5~m/s on LG to 1.2~m/s at the steepest ramp angle in each stage. Stair targets ranged from 0.5 to 1.0~m/s regardless of step geometry or direction.

To allocate more episodes to challenging terrains, we maintained an adaptive sampling score for each terrain group. At episode reset, a group was selected with probability proportional to its score, and a terrain configuration was sampled uniformly within that group. Failure-related termination increased the group's score, whereas completing the full episode with more than 10~m of forward progression decreased it. Difficult conditions received higher sampling weight as a result, while a lower bound preserved exposure to previously learned terrains (Appendix~\ref{sec:supp_terrain}).

Reward weights were adjusted across curriculum stages. Within Stage~3, \emph{Exo On} and \emph{No Exo} shared the same initial checkpoint, terrain-sampling rules, reward coefficients, and optimization settings. Three Stage~3 training seeds were evaluated. Terrain sampling, stage-specific reward coefficients, and optimization settings are detailed in Appendices~\ref{sec:supp_terrain} and~\ref{sec:supp_curriculum}, and in Table~\ref{tab:supp_curriculum_reward_coefficients}.

\subsubsection{Soft impedance control}

For each knee, the policy produced a stiffness command $u_k$ and a continuous blending command $u_s$ (Fig.~\ref{fig:overall_framework}C). The stiffness command mapped to a knee stiffness $K$ between 0 and 60~Nm/rad. At each control step, the controller computed torques for flexion ($T_{\mathrm{F}}$), extension ($T_{\mathrm{E}}$), and the zero-torque transition ($T_{\mathrm{T}}$) from knee angle $q$ and angular velocity $\dot{q}$:
\begin{equation}
\begin{aligned}
T_{\mathrm{F}} &= -0.3K(q-q_{\mathrm{F}}),\\
T_{\mathrm{E}} &= -K(q-q_{\mathrm{E}})-B_{\mathrm{E}}\dot{q},\\
T_{\mathrm{T}} &= 0.
\end{aligned}
\label{eq:soft_impedance_behaviors}
\end{equation}
The flexion and extension equilibrium angles were $q_{\mathrm{F}}=-65^{\circ}$ and $q_{\mathrm{E}}=0^{\circ}$, respectively, and extension damping was applied only in the flexion direction.

The blending command determined the relative weight of each behavior. After rate limiting and filtering, the command was evaluated on three overlapping Gaussian curves centered at each behavior's preferred command value. Normalizing the three responses by their sum produced smooth weights that summed to one. Near the transition center, weight concentrated on the zero-torque behavior, tapering exoskeleton torque as control shifted between flexion and extension. The blended torque was
\begin{equation}
T^{*}=w_{\mathrm{F}}T_{\mathrm{F}}+w_{\mathrm{T}}T_{\mathrm{T}}
 +w_{\mathrm{E}}T_{\mathrm{E}}.
\label{eq:soft_impedance_blend}
\end{equation}
In simulation, commanded torque was smoothly bounded at $\pm 22$~Nm to approximate the physical hardware torque limits. Gaussian parameters, the damping law, filtering, and torque saturation are detailed in Appendix~\ref{sec:supp_impedance} and Table~\ref{tab:supp_impedance_parameters}.

\subsubsection{Evaluation of simulated biomechanics and assistance}

The final \emph{Exo On} and \emph{No Exo} policies from each of the three Stage~3 training seeds were evaluated during LG at 1.2~m/s, $15^{\circ}$ RA and RD at 0.8~m/s, and SA and SD on stairs with a step height of 0.2~m at 0.5 and 0.6~m/s, respectively. For each seed, condition, and task, 20 deterministic rollout episodes were attempted, each lasting 25~s with a simulation control interval of 0.01~s. Horizontal velocity commands were calibrated to match the prescribed walking speeds. Episodes were eligible if they completed all 2500 control steps with attained mean speed within 0.02~m/s of the target. The first five eligible episodes in recorded order were selected for every seed, condition, and task, independently of biomechanical outcomes.

After excluding approximately the first 12.5~s, five complete right-leg gait cycles were extracted per selected episode. Initial contacts were defined as the instant when right vertical ground-reaction force exceeded 5~N and remained above that threshold for at least 0.3~s. Each contact-to-contact cycle was linearly interpolated to 101 points, averaged within each episode, and then averaged across the five episodes within each training seed. Group waveforms and variability were computed as the mean and sample standard deviation across the three seed-specific profiles with equal weight per seed.

Human likeness was evaluated by comparing sagittal-plane hip, knee, and ankle angles and moments against unassisted human reference profiles during LG, RA, and RD. Human ramp profiles came from the nine treadmill participants, and LG profiles came from a public dataset at the matched speed \cite{reznick2021lower}. Waveform agreement was quantified using $R^2$ (calculated relative to the measured waveform) and RMSE in original units, with no temporal shifting or amplitude fitting. Joint angles were expressed in degrees, and simulated joint moments in both conditions were normalized by the device-excluded model mass of 74.5~kg. The \emph{No Exo} comparison served as the primary assessment of human likeness.

Simulated assistance effects were evaluated from knee-load waveforms and their peak values. For each training seed, peak knee load was defined as the maximum of its episode-averaged waveform over the gait cycle. Seed-specific peaks were summarized as mean~$\pm$~standard deviation, and percentage changes were computed from across-seed mean peaks for \emph{Exo On} relative to \emph{No Exo}. Simulation comparisons were descriptive without inferential statistical testing.

\subsection{Policy distillation and real-time implementation}

\subsubsection{Knee exoskeleton hardware}

We used an open-source bilateral knee exoskeleton constructed from off-the-shelf components \cite{joshi2026KneeExo}. Total device mass is 3.5~kg, including the battery and embedded electronics. Each knee is actuated by a backdrivable quasi-direct-drive motor (AK80-9, CubeMars) with a rated peak torque of 22~Nm (limited to 18~Nm in this study) over a 0--120$^{\circ}$ range of motion, mounted to the limb via thigh, shank, and ankle cuffs. Onboard sensing on each leg consists of the actuator encoder and two inertial measurement units (IMUs) attached to the thigh and shank. A microcontroller on each leg (Teensy 4.1, PJRC) drives the motor and buffers incoming sensor data, while a waist-mounted embedded computer (Jetson Orin Nano, NVIDIA) polls the sensor streams, executes the trained TCN policy, and returns torque commands to each microcontroller.

\subsubsection{Policy distillation via behavior cloning}

The teacher policy generated paired wearable-sensor windows and right-knee impedance commands in simulation. A causal TCN mapped 0.95~s windows of right-thigh angular velocity, right-shank angular velocity, and right-knee angle to stiffness and blending commands. Dataset generation, network architecture, normalization, data augmentation, and optimization settings are detailed in Appendix~\ref{sec:supp_distillation}.

\subsubsection{Onboard inference and real-time control}

The distilled TCN was deployed on the onboard embedded computer using TensorRT. The control loop operated at 100~Hz, feeding normalized wearable-sensor windows to generate stiffness and blending commands for each knee. Inference executed asynchronously, and the control loop used the most recent network outputs. These commands were smoothed and combined with measured knee angle and angular velocity through the soft impedance law to compute exoskeleton torque.

During outdoor walking, a motion gate driven by recent thigh and shank angular velocities gradually suppressed exoskeleton torque when movement stopped and restored it once walking resumed (Appendix~\ref{sec:supp_motion_gate}). After torque scaling, commands passed through a first-order low-pass filter (time constant of 0.05~s) and were hard-limited to $\pm 18$~Nm to maintain stable motor operation.

\subsection{Human experiments}

We evaluated the deployed controller in two complementary human experiments: an outdoor walking experiment examining how exoskeleton torque scaled across terrains and self-selected speeds and how closely outdoor torque profiles matched simulation, and an indoor treadmill experiment evaluating the biomechanical effects of assistance on biological knee work and muscle activity under controlled ramp conditions. All procedures were approved by Carnegie Mellon University's Institutional Review Board (STUDY2026\_00000119) and conducted in accordance with the Declaration of Helsinki. All participants were young, healthy adults with no reported lower-extremity neurological or musculoskeletal conditions and provided written informed consent before participation. The outdoor and indoor cohorts overlapped partially, with some individuals completing both experiments and others completing only one; each experiment was analyzed separately as described below.

\subsubsection{Outdoor walking experiment}

\paragraph*{Participants and walking protocol.}
Nine healthy adults (9 males; age $25.9 \pm 4.6$~years, height $1.78 \pm 0.05$~m, body mass $74.5 \pm 7.9$~kg; mean~$\pm$~standard deviation) participated in the outdoor walking experiment. Participants first walked outdoors with active assistance for up to 3~min to familiarize themselves with the controller, after which the course was explained (Fig.~\ref{fig:outdoor_assistance}A). Each trial began with quiet standing followed by three squats for offline data synchronization. Participants then descended and ascended a $10^{\circ}$ ramp, walking the first 5.4~m slowly and the next 5.4~m quickly in each direction. On LG, they walked 5.7~m slowly and 10.1~m quickly. Finally, they ascended and descended seven stairs (rise of 0.15~m, tread of 0.30~m) at a self-selected pace. The course included two $90^{\circ}$ and two $180^{\circ}$ turns between bouts. Speed transitions were cued verbally without imposed speed targets: for slow walking, participants were instructed to ``walk as you normally would,'' whereas for fast walking they were instructed to ``walk as if you are catching a bus.'' Trials were video-recorded to identify bout boundaries.

\paragraph*{Walking-speed estimation.}
Each trial was segmented into eight walking bouts: slow and fast bouts for RD, RA, and LG, followed by SA and SD. Approximate bout boundaries were identified from video recordings and refined using sensor data based on stride period, knee flexion depth, and turn pauses. Each $180^{\circ}$ turn was assigned to the preceding bout and its duration excluded. Walking speed for each bout was calculated as the measured bout distance divided by walking duration excluding turns.

\paragraph*{Sensor synchronization and gait-cycle processing.}
For the outdoor experiment only, a wireless IMU (Muse, 221e) was attached to the midsole of the right shoe. Its signals were not supplied to the controller and were used solely for offline heel-strike detection from sagittal foot angular velocity. Swing peaks exceeding $50^{\circ}$/s with a prominence of at least $150^{\circ}$/s and minimum separation of 0.5~s were retained, and heel strike was defined as the first sample after each swing peak at which angular velocity became negative. Heel strikes occurring during $180^{\circ}$ turns were discarded. Strides were defined between consecutive right heel strikes and retained only if they fell entirely within one bout without overlapping a turn. Right commanded exoskeleton torque was normalized by participant body mass and resampled to 101 points per stride. Strides were averaged within each participant and bout, and participant means were averaged with equal weight.

\paragraph*{Simulation-to-outdoor profile comparison.}
Outdoor exoskeleton torque profiles were compared with profiles generated by the seed-3 teacher policy used to train the deployed controller. We ran 25~s simulations on matching terrains at target speeds spaced 0.1~m/s apart (time step of 0.01~s), calibrating the horizontal-speed command to approach each target speed. For each completed rollout, attained speed was computed from center-of-mass displacement over the final 10~s, and complete gait cycles within that interval were time-normalized to 101 points and averaged to obtain a reference torque profile. Outdoor torque was normalized by participant body mass and simulated torque by the 74.5~kg model mass.

Each participant's mean outdoor torque profile was paired with a same-terrain simulation profile by rounding both outdoor and attained simulation speeds to the nearest 0.1~m/s; when multiple simulations matched, the one closest to the unrounded outdoor speed was selected. Bouts without a matching simulation were excluded from the speed-matched analysis. For bouts faster than the fastest successful simulation on that terrain, we separately compared both those above-range bouts and in-range bouts against that fastest simulation profile to assess whether waveform correspondence declined beyond the simulated speed range (Appendix~\ref{sec:supp_outdoor_corr}). Fig.~\ref{fig:outdoor_assistance}D displays the successful simulation closest to each outdoor condition's mean speed, whereas the participant-level analysis used all available reference profiles.

\paragraph*{Outcome measures and statistical analysis.}
Waveform correspondence was quantified using Pearson's correlation coefficient between each participant's mean outdoor torque profile and the paired speed-matched simulation profile over the normalized gait cycle. Correlations were summarized by taking the median across eligible bouts within each participant and then reporting the median and interquartile range across participants; terrain-specific correlations were summarized as medians across eligible participant-bouts.

Speed-related changes in assistance were assessed from body-mass-normalized peak extension torque extracted from each participant's mean outdoor profile during slow and fast walking on RD, LG, and RA. Slow and fast conditions were compared separately for each terrain using unadjusted two-sided paired $t$-tests ($n=9$ participants) on participant-level peak values ($p<0.05$), with percentage increases computed from group means relative to slow walking. The relationship between attained speed and peak extension torque in teacher simulations was summarized descriptively.

\subsubsection{Indoor treadmill experiment}

\paragraph*{Participants and experimental protocol.}
Nine healthy adults (8 males, 1 female; age $25.4 \pm 2.4$~years, height $1.77 \pm 0.05$~m, body mass $75.5 \pm 10.5$~kg; mean~$\pm$~standard deviation) participated in the indoor treadmill experiment. Participants first walked without the exoskeleton for 3~min at 1.2~m/s on an instrumented treadmill (FIT5, Bertec) for treadmill familiarization, followed by up to 30~s of assisted walking on each ramp condition to familiarize themselves with the device while limiting fatigue. The main protocol comprised four 4~min trials combining $15^{\circ}$ RA and RD with \emph{Exo On} and \emph{No Exo}, all at 0.8~m/s. Trials within each device condition were grouped in a single block to avoid repeated donning and doffing, with block order and within-block terrain order randomized. Each block began with a 10~s quiet-standing static trial, and participants rested at least 5~min between walking trials (with additional rest on request). The first 2~min of each trial were excluded as adaptation, and the final 2~min were analyzed.

\paragraph*{Kinetic measurements and analysis.}
We placed 24 retroreflective markers on anatomical landmarks of the lower limbs and torso. Marker trajectories were captured at 100~Hz using an optical motion-capture system (Vicon Motion Systems), and ground-reaction forces were recorded at 1000~Hz from the instrumented treadmill, temporally synchronized with surface EMG. During \emph{Exo On}, onboard IMU signals, motor-encoder signals, and controller outputs were also time-synchronized and logged.

Static marker recordings were used to construct participant-specific OpenSim models \cite{delp2007opensim} for \emph{No Exo} and \emph{Exo On}. Both models shared identical segment lengths and baseline inertial properties, with device mass and inertia added to the \emph{Exo On} model. Joint angles and net joint moments were computed using the OpenSim Inverse Kinematics and Inverse Dynamics Tools. Biological knee moment during \emph{Exo On} was estimated by subtracting commanded exoskeleton torque from the inverse-dynamics knee moment under a consistent sign convention:
\begin{equation}
M_{\mathrm{bio}}(t)=M_{\mathrm{ID}}(t)-\tau_{\mathrm{exo,cmd}}(t).
\end{equation}
Model scaling, device inertia incorporation, signal filtering, and gait-event detection are detailed in Appendix~\ref{sec:supp_kinematics}.

\paragraph*{EMG measurements and processing.}
Surface EMG was recorded from the right vastus medialis and gastrocnemius medialis at 2148~Hz using wireless sensors (Trigno Avanti, Delsys). After sensor placement, participants performed maximum voluntary isometric contractions targeting each muscle to establish reference EMG levels. Signals were filtered, rectified, and normalized to a participant-specific reference prior to stride averaging; filtering, outlier handling, and normalization details are provided in Appendix~\ref{sec:supp_emg}.

\paragraph*{Outcome measures and statistical analysis.}
Assistance effects were evaluated using biological knee work and peak muscle activity. Biological knee power was computed as the product of biological knee moment and knee angular velocity, and positive and negative knee work were obtained by integrating the positive and negative portions of power over each gait cycle and normalizing by participant body mass. Positive work was analyzed during RA, and negative work during RD (retaining its negative sign in computation and reporting changes in magnitude). Work was averaged across analyzed cycles to yield one scalar value per participant and condition. Peak VM and GM activity values were extracted from each participant's mean gait-cycle EMG waveform over the full gait cycle during RA and over early stance (0--25\% of the gait cycle) during RD.

We compared \emph{Exo On} with \emph{No Exo} within each ramp direction using two-sided paired $t$-tests on participant-level knee work and peak VM activity ($n=9$ pairs per comparison). For each outcome, we applied the Holm correction across the RA and RD comparisons ($\alpha=0.05$ per outcome). Peak GM activity was reported descriptively. Group outcomes and gait-cycle waveforms are shown as mean~$\pm$~standard deviation, and percentage changes were calculated from group means relative to \emph{No Exo}.

\acknowledgments{This work was supported by the National Institutes of Health (NIH) R21 Award 1R21EB037268-02.}

\bibliographystyle{unsrtnat}
\bibliography{references}

\clearpage
\setcounter{topnumber}{2}
\setcounter{totalnumber}{3}
\appendix
\begin{center}
  {\Large\bfseries Appendix}
\end{center}
\vspace{0.25em}
\renewcommand{\thefigure}{A\arabic{figure}}
\renewcommand{\thetable}{A\arabic{table}}
\renewcommand{\theequation}{A\arabic{equation}}
\setcounter{figure}{0}
\setcounter{table}{0}
\setcounter{equation}{0}

\section{Simulation and Policy Training}\label{sec:supp_simulation}
Symbols used in the equations below are summarized in Table~\ref{tab:supp_notation}.

\begin{table}[htbp]
  \centering
  \small
  \caption{\textbf{List of notation.} Symbols used in the Appendix equations.}
  \label{tab:supp_notation}
  \begin{tabular}{lp{0.6\textwidth}}
    \toprule
    Symbol & Description \\
    \midrule
    \multicolumn{2}{l}{\textit{Terrain sampling}} \\
    $\theta$, $\theta_{\max}$ & Ramp angle and its stage-dependent maximum \\
    $v_{\mathrm{high}}$ & Upper bound of the sampled target speed \\
    $p_g$, $s_g$ & Sampling probability and adaptive score of terrain group $g$ \\
    \midrule
    \multicolumn{2}{l}{\textit{Rewards}} \\
    $r$, $r_{\mathrm{prior}}$, $r_{\mathrm{task}}$ & Total, motion-prior, and task rewards \\
    $\lambda_{\mathrm{prior}}$, $\lambda_{\mathrm{task}}$ & Weights of the motion-prior and task rewards \\
    $z$, $D(z)$ & State transition and its discriminator output \\
    $r_v$ & Velocity-tracking reward \\
    $v_x$, $v^{*}$, $\delta_v$ & Horizontal center-of-mass velocity, target velocity, and tolerance \\
    $k_v$, $k_{\omega}$ & Velocity-error and torso-rate sensitivities \\
    $\omega_{\mathrm{torso}}$ & Sagittal-plane torso angular velocity \\
    $c_{\mathrm{met}}$, $c_{\mathrm{exo}}$, $c_{\mathrm{load}}$, $c_{\mathrm{col}}$ & Metabolic, exoskeleton-effort, knee-load, and collision costs \\
    $w_v$, $w_{\mathrm{met}}$, $w_{\mathrm{exo}}$, $w_{\mathrm{load}}$, $w_{\mathrm{col}}$ & Weights of the velocity reward and cost terms \\
    $\dot{E}_m$ & Metabolic rate of muscle $m$ \\
    $i\in\{\mathrm{L},\mathrm{R}\}$ & Leg index \\
    $\tau_i$, $\tau_{\max}$ & Exoskeleton knee torque of leg $i$ and its maximum \\
    $L_i$, $L_{\mathrm{th}}$ & Knee joint load and its threshold \\
    $F_{v,i}$, $F_{h,i}$ & Vertical ground-reaction force and horizontal foot contact force \\
    $[x]_+$ & $\max(x,0)$ \\
    $\mathds{1}[\cdot]$ & Indicator function \\
    \midrule
    \multicolumn{2}{l}{\textit{Policy optimization}} \\
    $\mathcal{L}$ & Total PPO update loss \\
    $\mathcal{L}_{\mathrm{clip}}$, $\mathcal{L}_{V}$ & Clipped surrogate loss and value loss \\
    $\mathcal{H}$, $c_H$ & Policy entropy and its coefficient \\
    $\mathcal{L}_{\mathrm{sym}}$, $\lambda_{\mathrm{sym}}$ & Symmetry loss and its coefficient \\
    $o$, $\mu(o)$, $n_a$ & Observation, deterministic policy output, and action dimension \\
    $M_o$, $M_a$ & Left--right mirroring of observations and actions \\
    \midrule
    \multicolumn{2}{l}{\textit{Soft impedance control}} \\
    $u_k$, $u_s$ & Normalized stiffness and blending commands \\
    $K$, $K_{\min}$, $K_{\max}$ & Commanded stiffness and its bounds \\
    $q$, $\dot{q}$ & Knee angle and angular velocity \\
    $q_{\mathrm{F}}$, $q_{\mathrm{E}}$ & Flexion and extension equilibrium angles \\
    $j\in\{\mathrm{F},\mathrm{T},\mathrm{E}\}$, $T_j$ & Behavior index (flexion, zero-torque transition, or extension) and its torque \\
    $B_{\mathrm{E}}$, $B_{\mathrm{coeff}}$ & Extension damping and damping coefficient \\
    $\widetilde{w}_j$, $w_j$ & Unnormalized and normalized blending weights \\
    $c_j$, $\sigma_g$ & Center and width of the Gaussian blending kernel \\
    $T^{*}$, $\tau$ & Blended torque before and after bounding \\
    \midrule
    \multicolumn{2}{l}{\textit{Human data processing}} \\
    $M_{\mathrm{bio}}$, $M_{\mathrm{ID}}$, $\tau_{\mathrm{exo,cmd}}$ & Biological and inverse-dynamics knee moments, and commanded exoskeleton torque \\
    \bottomrule
  \end{tabular}
\end{table}

\subsection{Terrain generation and adaptive sampling}\label{sec:supp_terrain}
Level ground, constant-slope ramps, and stairs were procedurally generated as two-dimensional rigid tiled surfaces, matching the sagittal-plane musculoskeletal model.
Ramp slopes ranged from $-15^{\circ}$ to $15^{\circ}$ in $1^{\circ}$ increments.
Negative and positive slopes represented descent and ascent, respectively, and $0^{\circ}$ represented level ground.
Each ramp began with a horizontal tile followed by tiles aligned at a constant slope.
Stair terrains began with a 5~m level approach followed by horizontal treads.
Tread lengths were 0.25, 0.30, 0.35, or 0.40~m, and step heights were $\pm$0.05, $\pm$0.10, $\pm$0.15, or $\pm$0.20~m.
Positive and negative step heights represented stair ascent and descent, respectively.
Each terrain extended approximately 100~m, and geometrically identical terrain libraries were generated for the \emph{No Exo} and \emph{Exo On} models.

At each episode reset, tread length was sampled with equal probability from the four available values, independently of step height and ascent or descent.
Stage~1 limited ramps to $\pm10^{\circ}$ and stair heights to $\pm0.15$~m.
Stages~2 and 3 extended these limits to $\pm15^{\circ}$ and $\pm0.20$~m.
A target horizontal center-of-mass speed was then sampled uniformly and held constant throughout the episode.
For level ground and ramps, it ranged from 0.5~m/s to $v_{\mathrm{high}}=(2.5-1.3|\theta|/\theta_{\max})$~m/s.
Here, $\theta$ is the ramp angle, and $\theta_{\max}$ is $10^{\circ}$ in Stage~1 and $15^{\circ}$ in Stages~2 and 3.
Accordingly, the upper bound decreased from 2.5~m/s on level ground to 1.2~m/s at the largest absolute ramp angle in each stage.
For stairs, target speed was sampled uniformly between 0.5 and 1.0~m/s, independently of step height, tread length, and ascent or descent.
These ranges specify commanded horizontal speeds rather than attained walking speeds.

During training, terrain conditions were organized into four groups: level ground and moderate ramps, steep ramps, moderate stairs, and the most challenging stairs.
Each terrain group $g$ was sampled with probability $p_g=s_g/\sum_h s_h$, where $s_g$ was its adaptive sampling score.
Slope or stair geometry was then sampled uniformly within the selected group.
All scores were initialized to 1.0 and bounded between 0.1 and 1.0.
Each failure-related episode termination increased the corresponding score by 0.1.
Completing the maximum episode duration with more than 10~m of forward progression decreased the score by 0.05, so terrain groups with lower policy performance retained higher sampling probabilities.

\subsection{Reward design and motion prior}\label{sec:supp_reward}
The total policy reward combined a motion-prior reward and a task reward:
\begin{equation}
  r = \lambda_{\mathrm{prior}}r_{\mathrm{prior}} + \lambda_{\mathrm{task}}r_{\mathrm{task}},
\end{equation}
where the stage-dependent weights $\lambda_{\mathrm{prior}}$ and $\lambda_{\mathrm{task}}$ are listed in Table~\ref{tab:supp_curriculum_reward_coefficients}.

\begin{table}[htbp]
  \centering
  \small
  \caption{\textbf{Curriculum-learning reward parameters.} Coefficients and stage-dependent values are listed.}
  \label{tab:supp_curriculum_reward_coefficients}
  \begin{tabular}{lcccc}
    \toprule
    Term or parameter        & Symbol                    & Stage 1             & Stage 2             & Stage 3 \\
    \midrule
    Velocity tracking        & $w_v$                     & 1                   & 1                   & 1 \\
    Metabolic cost           & $w_{\mathrm{met}}$        & $1{\times}10^{-4}$  & $5{\times}10^{-4}$  & $5{\times}10^{-4}$ \\
    Exoskeleton effort       & $w_{\mathrm{exo}}$        & 0                   & 0                   & 0.05 \\
    Knee-load cost           & $w_{\mathrm{load}}$       & 0.05                & 0.025               & 0.20 \\
    Collision cost           & $w_{\mathrm{col}}$        & 7.5                 & 15                  & 15 \\
    Task-reward weight       & $\lambda_{\mathrm{task}}$ & 0.5                 & 0.5                 & 0.5 \\
    Motion-prior reward weight & $\lambda_{\mathrm{prior}}$ & 0.5              & 0.25                & 0.1 \\
    Velocity sensitivity (s$^{2}$\,m$^{-2}$) & $k_v$     & 1.02                & 2.04                & 2.04 \\
    Knee-load threshold (BW) & $L_{\mathrm{th}}$         & 3.0                 & 2.5                 & 2.5 \\
    \bottomrule
  \end{tabular}
\end{table}

The motion-prior reward was computed by the discriminator described in Section~\ref{sec:methods} \cite{peng2021amp}.
The discriminator received 44-dimensional transitions.
Each transition comprised two consecutive 22-dimensional kinematic states separated by 25~ms.
State features are defined in Section~\ref{sec:methods}.
The discriminator was a multilayer perceptron with two 512-unit hidden layers and ReLU activations.
Training used a least-squares adversarial objective, with target values of $+1$ and $-1$ for reference and policy-generated transitions, respectively.
Discriminator outputs were converted into the motion-prior reward as
\begin{equation}
  r_{\mathrm{prior}}(z) = \max\left[0,\, 1-\frac{1}{4}\left(D(z)-1\right)^2\right],
\end{equation}
where $D(z)$ denotes the discriminator output for transition $z$.
Stage-specific discriminator training and freezing are described in the curriculum subsection below.

The reference motion clips used by the discriminator are listed in Table~\ref{tab:supp_amp_motion_clips}.
Unnormalized sampling weights were 50 for the in-house overground clip, 5 for each ramp clip, and 2 for each stair clip.
These weights were normalized across the selected clips and used for both reference-transition sampling and simulation-state initialization.

\begin{table}[htbp]
  \centering
  \small
  \caption{\textbf{Reference motion data used to train the motion prior.} Stair trials of the same locomotion type were combined, and duration denotes cumulative recording duration.}
  \label{tab:supp_amp_motion_clips}
  \begin{tabular}{clccc}
    \toprule
    No. & Motion type               & Duration (s) & Data source                                    & Sampling probability (\%) \\
    \midrule
    1   & Overground walking        & 220          & In-house motion capture                        & 55.56 \\
    2   & $5^{\circ}$ ramp descent  & 20           & Scherpereel et al. \cite{scherpereel2023human} & 5.56 \\
    3   & $10^{\circ}$ ramp descent & 20           & Scherpereel et al. \cite{scherpereel2023human} & 5.56 \\
    4   & $5^{\circ}$ ramp ascent   & 20           & Scherpereel et al. \cite{scherpereel2023human} & 5.56 \\
    5   & $10^{\circ}$ ramp ascent  & 20           & Scherpereel et al. \cite{scherpereel2023human} & 5.56 \\
    6   & Stair ascent              & 12           & Scherpereel et al. \cite{scherpereel2023human} & 11.11 \\
    7   & Stair descent             & 11           & Scherpereel et al. \cite{scherpereel2023human} & 11.11 \\
    \bottomrule
  \end{tabular}
\end{table}

Task-related reward comprised velocity tracking and four cost terms:
\begin{equation}
  r_{\mathrm{task}} = w_v r_v - w_{\mathrm{met}}c_{\mathrm{met}} - w_{\mathrm{exo}}c_{\mathrm{exo}} - w_{\mathrm{load}}c_{\mathrm{load}} - w_{\mathrm{col}}c_{\mathrm{col}} .
\end{equation}
All weights were nonnegative, and their stage-dependent values are listed in Table~\ref{tab:supp_curriculum_reward_coefficients}.

In the task-reward terms below, $[x]_+=\max(x,0)$, and $\mathds{1}[\cdot]$ is the indicator function, which equals one when its condition holds and zero otherwise.
Velocity tracking rewarded keeping the horizontal center-of-mass velocity $v_x$ within a tolerance $\delta_v$ of the target velocity $v^{*}$:
\begin{equation}
  r_v = \exp\!\left(-k_v\left[\,|v_x-v^{*}|-\delta_v\right]_+^2\right)\exp\!\left(-k_{\omega}\omega_{\mathrm{torso}}^2\right),
\end{equation}
where $\delta_v=0.1$~m/s, $k_{\omega}=0.1$~s$^{2}$\,rad$^{-2}$, and the stage-dependent $k_v$ is listed in Table~\ref{tab:supp_curriculum_reward_coefficients}.
Its second exponential factor penalized excessive sagittal-plane angular velocity of the torso.

The four costs were
\begin{equation}
  \begin{aligned}
    c_{\mathrm{met}}  &= \sum_{m=1}^{18}\dot{E}_m, \\
    c_{\mathrm{exo}}  &= \sum_{i\in\{\mathrm{L},\mathrm{R}\}}\left(\frac{\tau_i}{\tau_{\max}}\right)^2, \\
    c_{\mathrm{load}} &= \min\!\left(\sum_{i\in\{\mathrm{L},\mathrm{R}\}}\mathds{1}[F_{v,i}>0.15]\,[L_i-L_{\mathrm{th}}]_+^2,\;100\right), \\
    c_{\mathrm{col}}  &= \sum_{i\in\{\mathrm{L},\mathrm{R}\}}\left(2\,\mathds{1}[F_{v,i}<0.5,\,F_{h,i}<-0.35]\,F_{h,i}^2 + 5\,\mathds{1}[F_{v,i}<0]\,F_{v,i}^2\right).
  \end{aligned}
\end{equation}
Metabolic cost $c_{\mathrm{met}}$ summed the instantaneous metabolic rates $\dot{E}_m$ of all 18 muscles, calculated using the Uchida--Umberger model \cite{umberger2003model,uchida2016stretching}.
Its components were activation and maintenance heat, muscle shortening and lengthening heat, and mechanical work.
Exoskeleton effort cost $c_{\mathrm{exo}}$ penalized the bilateral knee torques $\tau_i$, normalized by the maximum allowable torque $\tau_{\max}$.
Knee-load cost $c_{\mathrm{load}}$ penalized the knee load $L_i$ only above a stage-dependent threshold $L_{\mathrm{th}}$ and only during stance.
All forces were expressed in body weights (BW), and stance was defined as a vertical ground-reaction force $F_{v,i}$ above 0.15~BW.
Collision cost $c_{\mathrm{col}}$ discouraged backward foot contact during swing and nonphysical negative vertical ground-reaction forces.
Here, $F_{h,i}$ is the horizontal foot contact force, negative when directed backward, and swing was defined as $F_{v,i}<0.5$~BW.
Knee-load and collision costs were disabled for the first 26 policy steps (0.65~s) after initialization to avoid penalizing transient initialization forces.

\subsection{Curriculum and policy optimization}\label{sec:supp_curriculum}
Training followed a three-stage curriculum.
Stages~1 and 2 trained unassisted locomotion on progressively more difficult terrain, and Stage~3 fine-tuned matched \emph{Exo On} and \emph{No Exo} branches.
At each curriculum transition, the actor and critic parameters were initialized from the preceding stage.
Observation-normalization statistics were frozen after the first 5 million frames of Stage~1 and transferred unchanged to subsequent stages.

Stage~1 trained unassisted locomotion in the \emph{No Exo} condition, with zero knee torques and no added exoskeleton mass.
Ramps spanned $-10^{\circ}$ to $10^{\circ}$, and stair step heights spanned $\pm0.05$ to $\pm0.15$~m.
Initial forward pelvis position was randomized between 0 and 5~m to vary the starting location relative to terrain transitions.
Both the policy and the discriminator were trained from scratch for 500 million environment frames.

Stage~2 continued training in the \emph{No Exo} condition while increasing terrain severity.
Ramp range expanded to $-15^{\circ}$ to $15^{\circ}$, and maximum stair height increased to $\pm0.20$~m.
Initial forward pelvis position was fixed at 0~m to provide a consistent approach to the more challenging terrain.
Stage~2 initialized the actor, critic, observation-normalization statistics, and discriminator from Stage~1.
The discriminator and its input normalizer were then frozen.
Actor and critic training continued for an additional 500 million environment frames.
Although the discriminator was no longer updated, its output continued to provide the motion-prior reward.

In Stage~3, the Stage~2 policy initialized two independently fine-tuned branches: \emph{Exo On} and \emph{No Exo}.
Both branches shared the same initial policy, terrain distribution, reward coefficients, and optimization settings, including the expanded Stage~2 terrain ranges.
In the \emph{Exo On} branch, the virtual exoskeleton mass was included and the learned soft impedance controller applied bilateral knee assistance.
The virtual exoskeleton matched the 3.5~kg physical device, adding 0.90~kg to the pelvis, 0.91~kg to each thigh, and 0.39~kg to each shank \cite{joshi2026KneeExo}.
Segment inertias were increased in proportion to the added mass, while segment centers of mass were unchanged.
In the \emph{No Exo} branch, the exoskeleton mass was omitted and the knee torques remained zero.
A matched \emph{No Exo} branch allowed assistance effects to be evaluated without confounding from additional training or differences in policy initialization.
Each branch was trained for 250 million environment frames, while the discriminator and observation-normalization statistics remained frozen.
Table~\ref{tab:supp_curriculum_reward_coefficients} summarizes the stage-dependent weights of the learning objective in Section~\ref{sec:methods} and the remaining reward parameters.

Across all stages, policies were optimized using proximal policy optimization (PPO) \cite{schulman2017proximal} with 40 parallel environments and a policy control interval of 0.025~s.
Actor and critic networks each contained two 512-unit hidden layers with ReLU activations.
PPO used a discount factor of 0.99, a generalized-advantage-estimation parameter of 0.95, and a clipping parameter of 0.2.
Actor and critic learning rates were $5{\times}10^{-5}$ and $1{\times}10^{-4}$, respectively.
Each update minimized
\begin{equation}
  \mathcal{L} = \mathcal{L}_{\mathrm{clip}} + \mathcal{L}_{V} - c_H\mathcal{H} + \lambda_{\mathrm{sym}}\mathcal{L}_{\mathrm{sym}},
\end{equation}
where $\mathcal{L}_{\mathrm{clip}}$ is the clipped PPO surrogate loss, $\mathcal{L}_{V}$ is a smooth-L1 value loss, and $\mathcal{H}$ is the policy entropy.
The entropy coefficient was $c_H=5{\times}10^{-4}$.
The symmetry loss encouraged mirrored observations to produce mirrored actions:
\begin{equation}
  \mathcal{L}_{\mathrm{sym}} = \mathbb{E}_{o}\left[\frac{1}{n_a}\left\lVert\mu(o) - M_a\mu(M_o o)\right\rVert^2\right],
\end{equation}
where $\mu$ is the deterministic policy output, $n_a$ is the action dimension, and $M_o$ and $M_a$ swap the left and right components.
Its coefficient $\lambda_{\mathrm{sym}}$ was 4 in Stage~1 and 6 in Stages~2 and~3.

\subsection{Policy distillation}\label{sec:supp_distillation}
The teacher policy relied on privileged simulation observations unavailable on hardware.
Behavior cloning \cite{pomerleau1988alvinn,bain1995framework} was therefore used to obtain a wearable-sensor controller for real-time deployment.
For data collection, the final \emph{Exo On} teacher policy from training seed~3 was rolled out deterministically in 30 parallel environments.
Rollouts covered randomized terrain with both constant and time-varying target speeds.
A total of 50 million simulation frames were generated at 100~Hz.
Each training sample paired a 95-sample sensor window (0.95~s) with the corresponding teacher commands.
Sensor inputs comprised the sagittal angular velocities of the right thigh and shank and the right knee angle.
Targets were the teacher's two normalized right-knee commands, stiffness and blending.
The first 95 steps of each episode were excluded.
Each sensor channel was normalized using statistics of the collected dataset.

A causal temporal convolutional network (TCN) served as the distilled controller, mapping the $3\times95$ sensor window directly to both exoskeleton commands.
It comprised five residual temporal blocks with 80 channels each.
Blocks used a kernel size of 5 and dilation factors of 1, 2, 4, 8, and 16.
Training minimized the mean-squared error between TCN and teacher commands for 10 epochs.
AdamW was used with a batch size of 256, a learning rate of $5\times10^{-4}$, and a weight decay of $10^{-4}$.
Dataset shards were divided into 90\% training and 10\% validation sets.
To improve robustness to sensor imperfections, three augmentations were applied.
Gaussian noise was added to the angular-velocity channels in 70\% of motion windows, with a standard deviation drawn uniformly from 0.01 to 0.03 (or from 0.05 to 0.10 in 15\% of noised windows) in normalized units, and a constant bias of up to $\pm3^\circ$ was added to the knee-angle channel.
Synthetic zero-motion windows labeled with a predefined stop command were also included at a proportion of 2.5\%.

\section{Exoskeleton Control}\label{sec:supp_exoskeleton}
\subsection{Soft impedance controller}\label{sec:supp_impedance}
Each knee was assisted by three predefined impedance behaviors: flexion, zero-torque transition, and extension.
Rather than switching between them at detected gait events, the controller blended their torques continuously according to two policy commands.
We refer to this scheme as soft impedance control.

The flexion behavior pulled the knee toward a flexed equilibrium angle.
The zero-torque transition behavior produced no torque, and the extension behavior pulled the knee toward full extension with damping:
\begin{equation}
  \begin{array}{lcl}
    T_{\mathrm{F}} &=& -0.3K(q-q_{\mathrm{F}}), \\[3pt]
    T_{\mathrm{T}} &=& 0, \\[3pt]
    T_{\mathrm{E}} &=& -K(q-q_{\mathrm{E}}) - B_{\mathrm{E}}\dot{q}.
  \end{array}
\end{equation}
Here, $K$ is the commanded stiffness and $q$ is the knee angle, which is zero at full extension and negative in flexion.
Equilibrium angles were $q_{\mathrm{F}}=-65^{\circ}$ and $q_{\mathrm{E}}=0^{\circ}$.
Extension damping was applied only while the knee moved toward flexion:
\begin{equation}
  B_{\mathrm{E}} =
  \begin{cases}
    4B_{\mathrm{coeff}}\sqrt{K}, & \dot{q}\leq0, \\
    0,                       & \dot{q}>0.
  \end{cases}
\end{equation}

The policy used these three behaviors through two normalized commands: a stiffness command $u_{k}$ and a blending command $u_{s}$.
The stiffness command was linearly mapped from $[-1,1]$ to the stiffness $K$ within the allowable range $[K_{\min},K_{\max}]$.
Both commands and the measured knee kinematics were smoothed by first-order low-pass filters before use.
Time constants were 0.05~s for $u_{k}$ and the knee angle, 0.1~s for $u_{s}$, and 0.15~s for the knee angular velocity. On the exoskeleton hardware, $u_{s}$ was also rate-limited to 20~s$^{-1}$.

The blending command determined how much each behavior contributed to the exoskeleton torque through Gaussian blending.
For each behavior $j\in\{\mathrm{F},\mathrm{T},\mathrm{E}\}$, the blending weight was
\begin{equation}
  \begin{array}{lcl}
    \widetilde{w}_{j} &=& \displaystyle\exp\left[-\frac{(u_{s}-c_j)^2}{2\sigma_g^2}\right], \\[4pt]
    w_{j}             &=& \displaystyle\frac{\widetilde{w}_{j}}{\sum_k\widetilde{w}_{k}} ,
  \end{array}
\end{equation}
with centers $c_{\mathrm{F}}=-0.85$, $c_{\mathrm{T}}=0$, and $c_{\mathrm{E}}=0.85$.
Normalization ensured that the three weights summed to one.
The exoskeleton torque was the weighted sum of the behavior torques, smoothly bounded by the maximum torque $\tau_{\max}$:
\begin{equation}
  \begin{array}{lcl}
    T^{*} &=& \displaystyle\sum_j w_{j}T_{j}, \\[5pt]
    \tau  &=& \displaystyle\tau_{\max}\tanh\left(\frac{T^{*}}{\tau_{\max}}\right).
  \end{array}
\end{equation}
Exoskeleton torque was therefore determined by the impedance laws and the measured knee kinematics.
The same controller was applied independently to each knee in simulation and on the exoskeleton hardware (controller parameters in Table~\ref{tab:supp_impedance_parameters}).

\begin{table}[htbp]
  \centering
  \small
  \caption{\textbf{Soft impedance controller parameters.} Values used in the simulated \emph{Exo On} condition are listed; hardware-specific torque limiting is described in Section~\ref{sec:methods}.}
  \label{tab:supp_impedance_parameters}
  \begin{tabular}{lcc}
    \toprule
    Parameter                              & Symbol               & Value \\
    \midrule
    Policy control interval (s)            & $\Delta t$           & 0.025 \\
    Minimum stiffness (Nm/rad)             & $K_{\min}$           & 0 \\
    Maximum stiffness (Nm/rad)             & $K_{\max}$           & 60 \\
    Maximum knee torque (Nm)               & $\tau_{\max}$        & 22 \\
    Damping coefficient                    & $B_{\mathrm{coeff}}$ & 0.2 \\
    Stiffness filter time constant (s)     & $t_K$                & 0.05 \\
    Blending-command filter time constant (s) & $t_s$             & 0.1 \\
    Knee-angle filter time constant (s)    & $t_q$                & 0.05 \\
    Knee-velocity filter time constant (s) & $t_{\dot{q}}$        & 0.15 \\
    Flexion equilibrium angle ($^{\circ}$) & $q_{\mathrm{F}}$     & $-65$ \\
    Gaussian blending width                & $\sigma_g$           & 0.3 \\
    \bottomrule
  \end{tabular}
\end{table}

\subsection{Motion gate}\label{sec:supp_motion_gate}
During outdoor walking, a motion gate faded assistance out when a leg stopped moving and faded it back in when walking resumed.
For each leg, an activity score was calculated from the thigh and shank angular velocities only, as their mean absolute normalized value over the most recent 0.2~s.
The leg was classified as active when the score remained above 0.40 for 0.15~s and as inactive when it remained below 0.25 for 0.15~s.
A gate value between 0 and 1 then moved toward one for an active leg and toward zero for an inactive leg.
Its time constants were 0.40~s for fading in and 0.12~s for fading out.
Multiplying the commanded stiffness by this gate changed the exoskeleton torque smoothly instead of switching it abruptly.

\section{Human Experiment Data Processing}\label{sec:supp_processing}
\subsection{EMG signal processing}\label{sec:supp_emg}
Raw electromyography (EMG) signals were resampled to 1000~Hz, demeaned, and band-pass filtered between 10 and 499~Hz using a fourth-order zero-lag Butterworth filter.
Linear envelopes were obtained by full-wave rectification and low-pass filtering at 8~Hz with a fourth-order zero-lag Butterworth filter.
For each muscle, samples in the maximum voluntary isometric contraction linear envelope exceeding the mean by more than three standard deviations were treated as outliers and replaced by linear interpolation.
Next, the maximum of a 250~ms moving average of the cleaned envelope was calculated.
Each muscle's normalization reference was the larger of this value and the maximum linear-envelope amplitude across all ramp-ascent and ramp-descent walking trials.
EMG amplitudes were divided by this reference value and expressed as a percentage of maximum voluntary contraction (\%MVC).
Individual strides were time-normalized to 101 points and ensemble-averaged for each participant, terrain, and exoskeleton condition.

\subsection{Joint kinematics and kinetics processing}\label{sec:supp_kinematics}
Lower-limb joint kinematics and kinetics were calculated using OpenSim \cite{delp2007opensim}.
Static marker recordings were used to prepare participant-specific models for the \emph{No Exo} and \emph{Exo On} conditions from the generic \texttt{gait2392} model.
Anatomical scaling was based on the participant's body mass and segment dimensions estimated from distances between anatomical markers.
Before device incorporation, both condition-specific models had identical segment lengths, masses, centers of mass, and inertias.

In the \emph{Exo On} model, the exoskeleton mass and inertia were added as in the simulation model (Appendix~\ref{sec:supp_simulation}).

Marker trajectories were supplied to the inverse-kinematics analysis without additional filtering in the OpenSim processing pipeline.
Inverse dynamics was then performed using the scaled model, inverse-kinematics joint coordinates, and measured ground-reaction forces and centers of pressure.
Joint-coordinate trajectories were low-pass filtered at 6~Hz within the OpenSim Inverse Dynamics Tool.
Ground-reaction data were supplied to inverse dynamics without additional filtering.
Muscle forces were excluded from the inverse-dynamics calculation.

For the \emph{Exo On} condition, inverse dynamics yielded the net generalized moment of the combined human--exoskeleton model.
The biological knee moment was then estimated as
\begin{equation}
  M_{\mathrm{bio}}(t) = M_{\mathrm{ID}}(t) - \tau_{\mathrm{exo,cmd}}(t),
\end{equation}
where $M_{\mathrm{ID}}$ is the knee moment calculated by OpenSim and $\tau_{\mathrm{exo,cmd}}$ is the commanded exoskeleton torque.
Both quantities followed the same knee-coordinate sign convention.

For subsequent analysis, joint angles and moments were low-pass filtered at 6~Hz with a fourth-order zero-lag Butterworth filter.
Joint moments were normalized by participant body mass and expressed in Nm/kg.
Gait events were identified from the vertical ground-reaction force using a threshold of 4\% of body weight.
Before event detection, this force was low-pass filtered at 10~Hz with a second-order zero-lag Butterworth filter.
Each gait cycle was time-normalized to 101 points.

\section{Additional Results and Comparisons}\label{sec:supp_text}
\subsection{Simulation and treadmill assistance profiles}

\begin{figure}[htbp]
  \centering
  \includegraphics[width=\linewidth]{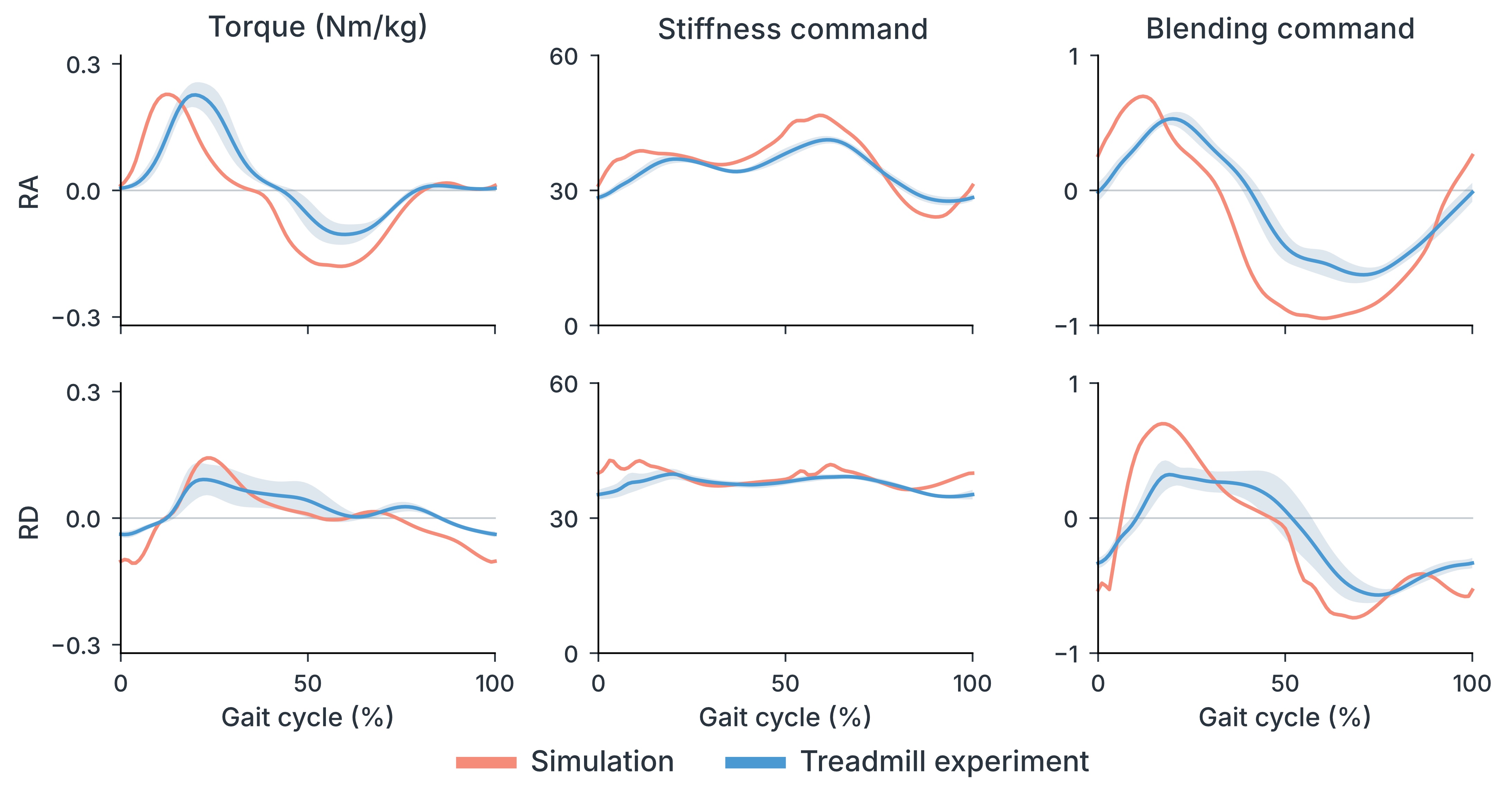}
  \caption{\textbf{Simulated and measured assistance profiles during treadmill ramp walking.} Body-mass-normalized commanded torque, knee stiffness, and blending command over the gait cycle during $15^{\circ}$ ramp ascent (RA, top) and descent (RD, bottom) for the seed-3 simulation (coral) and human participants (blue). Lines show means across five simulation episodes or nine participants, and shading shows standard deviation across participants.}
  \label{fig:supp_sim_vs_real_profile}
\end{figure}

We assessed whether the assistance profiles learned in simulation were retained after deployment of the wearable-sensor controller.
During $15^{\circ}$ treadmill ramp ascent (RA) and ramp descent (RD), commanded torque and blending profiles from the deployed controller correlated with those of the seed-3 teacher simulation ($r=0.83$ to $0.95$, computed at zero temporal lag; Fig.~\ref{fig:supp_sim_vs_real_profile}).
Stiffness profiles agreed more closely during RA ($r=0.92$) than during RD ($r=0.30$), and RD stiffness showed the largest difference between simulation and deployment among the compared profiles.

\subsection{Outdoor waveform correspondence across terrains and speeds}\label{sec:supp_outdoor_corr}

\begin{figure}[htbp]
  \centering
  \includegraphics[width=0.94\linewidth]{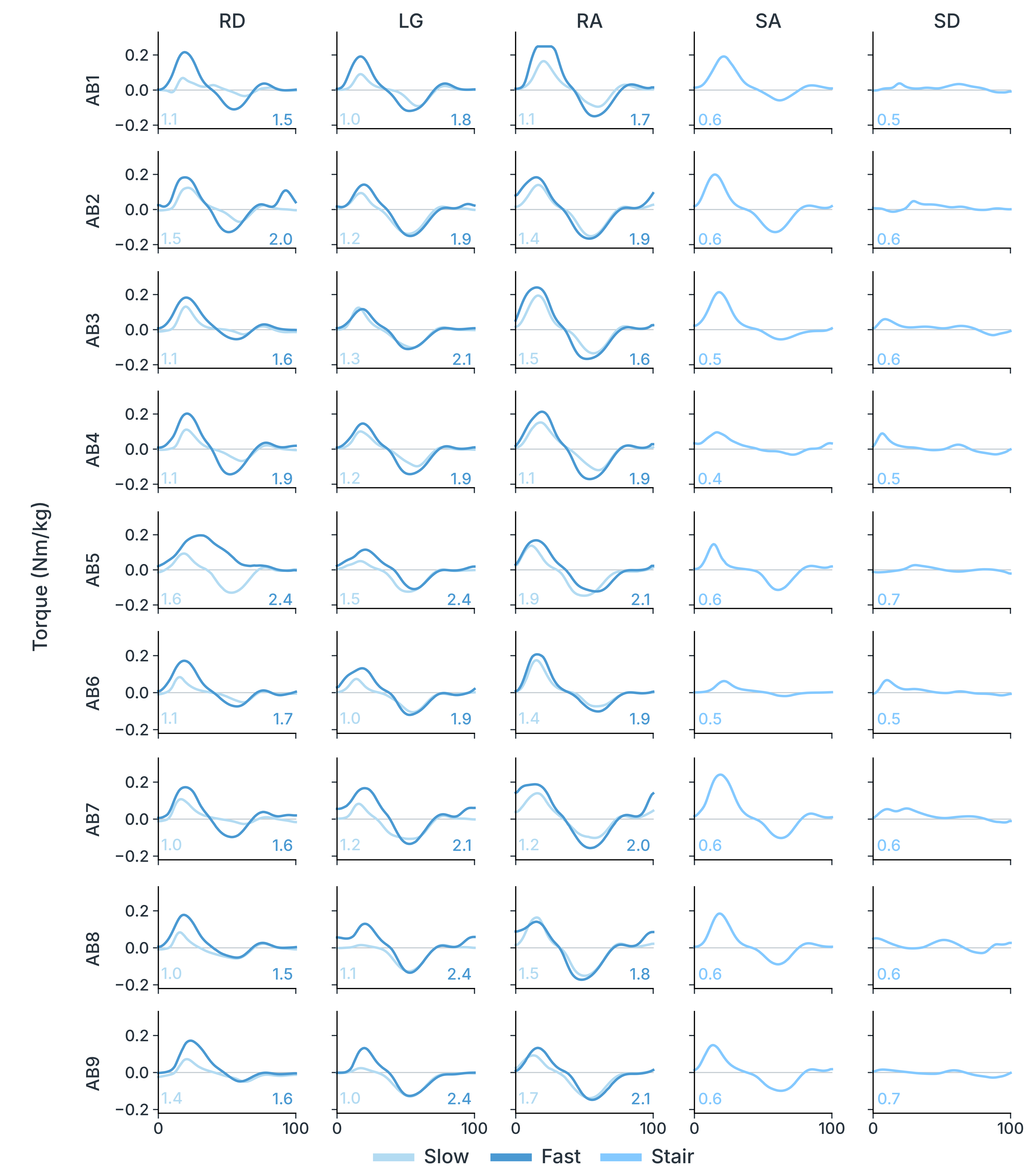}
  \caption{\textbf{Individual outdoor assistance profiles across terrains and speeds.} Mean body-mass-normalized knee torque command (extension positive) over the gait cycle for each participant (rows, AB1 to AB9) during ramp descent (RD), level ground (LG), ramp ascent (RA), stair ascent (SA), and stair descent (SD) (columns). Light and dark blue show slow and fast walking; stairs were walked at one self-selected pace. Numbers give bout-average path speeds (m/s).}
  \label{fig:supp_outdoor_individual_profiles}
\end{figure}

Across the 64 speed-matched outdoor participant-bouts (Fig.~\ref{fig:supp_outdoor_individual_profiles}), median Pearson correlations between outdoor and simulated torque profiles were 0.912 during RA (11 bouts), 0.859 during level ground (LG; 18 bouts), 0.825 during RD (17 bouts), and 0.51 during stair descent (SD).
The remaining eight bouts exceeded the fastest successful simulation speed on that terrain (six during fast RA, one during slow RA, and one during fast RD).
When compared against the fastest successful simulation profile on the same terrain, fast RA yielded comparable median correlations for in-range bouts (0.906 across 3 bouts; median extension peak timing difference of 4.50\% of the gait cycle) and above-range bouts (0.908 across 6 bouts; timing difference of 4.25\%).
For the single above-range bouts in slow RA and fast RD, correlations against the fastest simulation profile were 0.816 (versus 0.865 across 8 in-range bouts) and 0.711 (versus 0.882 across 8 in-range bouts), respectively.

\subsection{Comparison of simulated and measured assistance effects}
\begin{figure}[htbp]
  \centering
  \includegraphics[width=\linewidth]{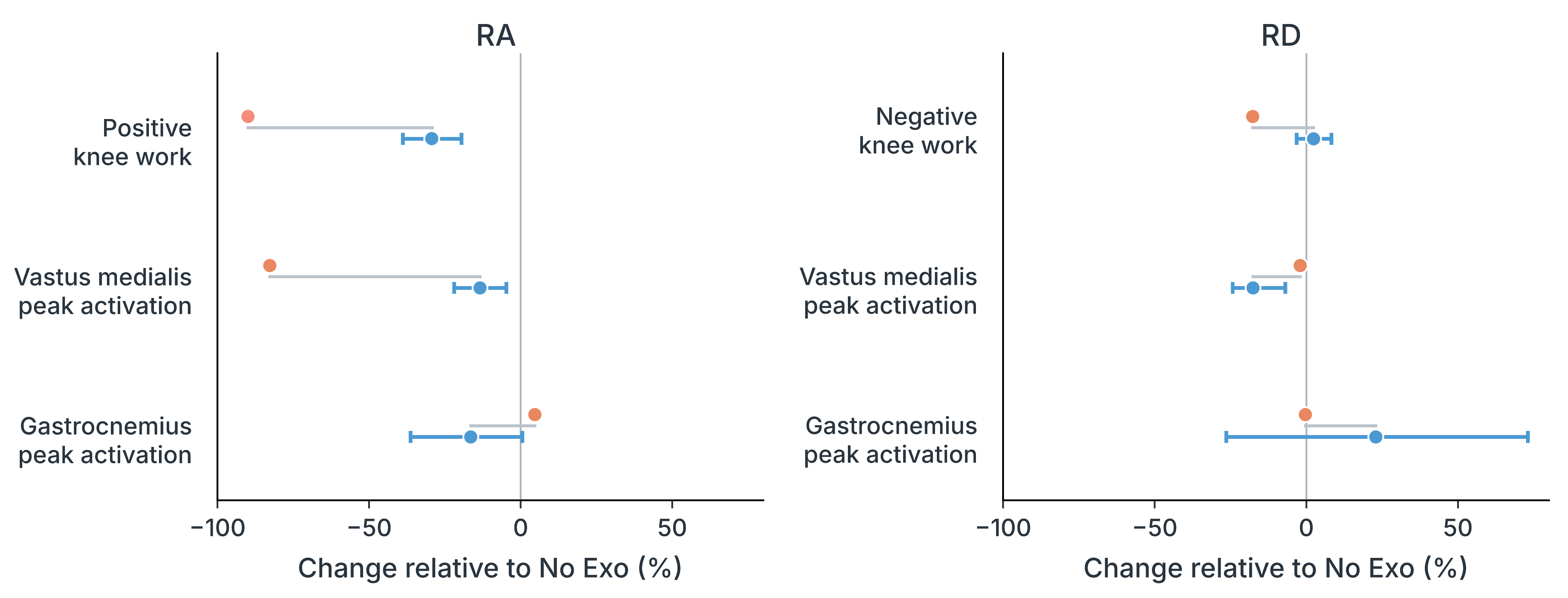}
  \caption{\textbf{Comparison of simulated and measured assistance effects.} Relative change from \emph{No Exo} to \emph{Exo On} in knee work and peak muscle activity during $15^{\circ}$ ramp ascent (RA, left) and descent (RD, right) at 0.8~m/s for the seed-3 simulation (coral) and nine participants (blue). Simulated vasti and gastrocnemius activations are compared with measured vastus medialis and gastrocnemius medialis electromyography (EMG). Negative knee work is compared by magnitude, and negative values indicate reductions. Error bars show participant bootstrap 95\% confidence intervals; simulation values are point estimates.}
  \label{fig:supp_simulation_human_effects}
\end{figure}

We compared changes in knee work and muscle activation in the seed-3 teacher simulation with changes in knee work and EMG in the indoor treadmill experiment (Fig.~\ref{fig:supp_simulation_human_effects}).
Both comparisons used $15^{\circ}$ RA and RD at 0.8~m/s.
For each simulation condition, we used the first five eligible episodes from the main simulation analysis, each with five complete gait cycles.
Positive and negative knee work were obtained by integrating the corresponding portions of knee joint power over each complete cycle.
Work was normalized by the device-excluded model mass of 74.5~kg in both conditions.
Negative work was compared using its magnitude.
Simulated activation peaks were extracted from each episode's mean waveform, and human peaks from participant-mean EMG waveforms.
Peak windows were the full cycle for RA and 0--25\% of the gait cycle for RD.

For each outcome, the percentage change was calculated from the condition means.
Human confidence intervals were obtained from 10,000 paired-participant bootstrap resamples.
Simulation effects were displayed as point estimates because the five episodes came from one model and one training seed.
These comparisons describe the direction and magnitude of changes in related outcomes; they do not treat model activation as a direct EMG prediction or establish quantitative equivalence between simulation and experiment.

\end{document}